\documentclass{article}
\usepackage{iclr2027_conference,times}

\usepackage{amsmath,amsfonts,bm}

\def\eqref#1{equation~\ref{#1}}

\def\1{\bm{1}}

\DeclareMathAlphabet{\mathsfit}{\encodingdefault}{\sfdefault}{m}{sl}
\SetMathAlphabet{\mathsfit}{bold}{\encodingdefault}{\sfdefault}{bx}{n}

\usepackage{amsmath,amssymb,amsthm,mathtools}
\usepackage{booktabs,longtable,tabularx,array}
\usepackage{graphicx, float, placeins, algorithm, algpseudocode}
\usepackage{xurl}
\usepackage[hidelinks]{hyperref}
\usepackage{etoolbox}

\let\originalparagraph\paragraph
\renewcommand{\paragraph}[1]{%
  \vspace{-0.3cm}
  \originalparagraph{#1}
}
\title{MolToken: Scaling a Molecular Foundation Model with Unified Graph Tokenization across Chemical and Biological Space}

\author{%
Shanyuan Cui\textsuperscript{1}, Zeyuan Guo\textsuperscript{1}, Enmao Diao\textsuperscript{2}, Xinhao Song\textsuperscript{3} \\
\textbf{Chunchen Wang\textsuperscript{1}, Li Sun\textsuperscript{1}, Philip S. Yu\textsuperscript{4}, Chuan Shi\textsuperscript{1}} \\
{\normalfont\small \textsuperscript{1}Beijing University of Posts and Telecommunications} \\
{\normalfont\small \textsuperscript{2}DreamSoul \quad \textsuperscript{3}Shanghai Jiao Tong University} \\
{\normalfont\small \textsuperscript{4}University of Illinois at Chicago} \\
{\normalfont\small\texttt{cuishanyuanai@bupt.edu.cn}}%
}

\iclrfinalcopy 
\begin{document}

\maketitle
\lhead{\textit{Preprint}}


\begin{abstract}

A central goal of molecular foundation modeling is to jointly model chemical and biological space. However, existing molecular foundation models often retain class-specific representations and encoding schemes even in joint modeling, while scaling behavior under a unified chemical representation remains underexplored. We introduce \textbf{MolToken}, a \textbf{Mol}ecular foundation model with unified graph \textbf{Token}ization across chemical and biological space. MolToken maps small molecules, peptides, proteins, DNA, and RNA into a unified atom-level graph space. Strictly reversible Frequency Dual Depth First Search (FDDFS) serialization and Byte Pair Encoding (BPE) yield a unified vocabulary for joint pre-training with a single autoregressive Transformer. BPE reduces the total length of FDDFS sequences by a factor of approximately $71.8$, making atom-level modeling more tractable. We systematically compare joint and single-domain pre-training across model sizes and data scales. Within the evaluated range, compute-optimal model and data scales follow power laws, while optimal loss decreases approximately linearly with log compute. Out-of-sample experiments support loss prediction at substantially larger compute. Cross-domain comparisons reveal domain-dependent benefits and trade-offs of joint training and suggest that single-domain scaling cannot substitute for cross-domain data coverage. Downstream fine-tuning further demonstrates the adaptability of the unified pretrained backbone to molecular generation and design.

\end{abstract}

\vspace{-0.5cm}
\section{Introduction}
\label{sec:introduction}
\vspace{-0.3cm}
In recent years, deep learning has been widely applied to molecular modeling and design, achieving substantial progress in drug-like molecule generation~\citep{peng2026unified}, molecular property prediction~\citep{liu2021pre}, peptide and protein design~\citep{li2024full}, and nucleic acid modeling~\citep{nguyen2023hyenadna}. A growing number of specialized models have been developed for molecules of different types and scales, advancing AI-assisted drug discovery and design.

However, existing methods are typically developed for specific molecular classes and rely on distinct representations. Small molecules are commonly represented as SMILES~\citep{weininger1988smiles}, SELFIES~\citep{krenn2020self}, or molecular graphs~\citep{ji2024exploring}; proteins and peptides are typically modeled as amino acid sequences~\citep{li2026speaking}; and DNA and RNA~\citep{nguyen2023hyenadna} are primarily represented as nucleotide sequences. This representational heterogeneity places different molecular classes in separate representation spaces, making it difficult for a single model to natively learn shared chemical regularities across molecular types and scales, thereby limiting the development of unified molecular foundation models.

Overcoming this representational heterogeneity to build a unified foundation model across molecular types and scales presents two key challenges. 
\emph{How can a single model learn a unified representation across molecular domains?} Some existing methods integrate molecular domains through fusion of discrete structural tokens produced by multiple domain-specific encoders~\citep{pei2026biomatrix} or token-level fusion of class-specific sequence representations~\citep{li2026speaking}, but still rely on class-specific representations and encoding schemes. 
\emph{How can we quantify the benefits of joint over single-domain pre-training as scale increases?} In frameworks based on domain-specific encoding and cross-domain fusion, scaling involves multiple encoders and representation fusion, complicating controlled comparisons of scaling behavior between multi-domain and single-domain pre-training. Whether joint pre-training offers benefits beyond scaling single-domain pre-training alone, and how these benefits vary with model and data scales, remain to be systematically investigated.

\begin{figure*}
    \centering
\vspace{-0.7cm}
    \includegraphics[width=.7\textwidth]{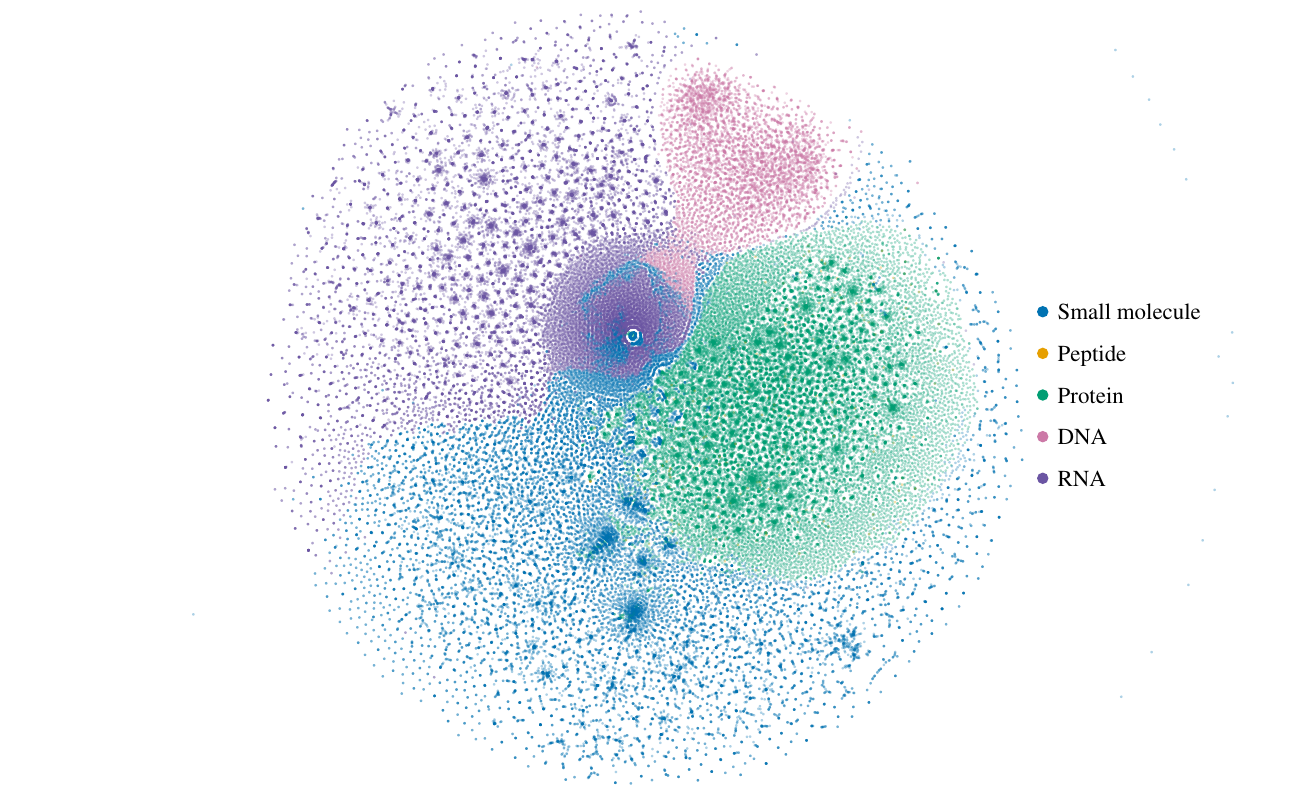}
\vspace{-0.3cm}
    \caption{
    t-SNE visualization of molecular samples based on normalized BPE token-frequency vectors.
    Each point represents one sample, whose atom--level graph is serialized by FDDFS and tokenized using a BPE vocabulary shared across five molecular domains.
    }
    \label{fig:tsne}
\end{figure*}

To address these challenges, we propose \textbf{MolToken}, a unified molecular foundation model spanning small molecules, peptides, proteins, DNA, and RNA. MolToken constructs a naturally unified graph tokenizer across molecular domains using atom-level graphs, strictly reversible \emph{Frequency Dual Depth First Search} (FDDFS) serialization, and Byte Pair Encoding (BPE)~\citep{gage1994new}. Rather than fusing representations from multiple domain-specific encoders, it jointly learns a unified vocabulary across chemical and biological space, enabling joint pre-training with a single autoregressive Transformer. As shown in Figure~\ref{fig:tsne}, the five molecular domains form distinct yet overlapping distributions in the unified token space, retaining domain-specific structure while exhibiting cross-domain continuity. This unified representation and modeling framework enables us to compare the scaling behavior of joint and single-domain pre-training, examining how the benefits of joint training vary with model parameter count and training data size. We further evaluate the pretrained models across diverse molecular downstream tasks to assess their cross-task transferability and generalization.

In this work, our contributions can be summarized as follows:

\begin{itemize}
\vspace{-0.2cm}
    \item \textbf{Unified Molecular Representation and Modeling.} We introduce MolToken, a molecular foundation model with unified graph tokenization across chemical and biological space. Specifically, we combine atom-level graphs, strictly reversible FDDFS serialization, and BPE tokenization to learn a vocabulary shared across molecular domains, enabling joint modeling of small molecules and biopolymers with a single autoregressive Transformer.

    \item \textbf{Scaling Analysis across Molecular Domains.} We systematically study the scaling behavior of joint and single-domain pre-training within a unified representation and modeling framework. We examine how model parameter count, training data size, and domain composition affect joint and domain-specific pre-training performance.

    \item \textbf{Empirical Findings on Compression and Scaling.} BPE reduces the total length of FDDFS sequences by a factor of approximately $71.8$, making joint pre-training across molecular domains computationally feasible. The scaling relations for joint pre-training support out-of-sample prediction, while domain-specific comparisons reveal distinct scaling behavior. Within the evaluated range, our results suggest that single-domain scaling cannot substitute for cross-domain data coverage. We also achieve competitive performance on downstream tasks spanning multiple molecular domains.
\end{itemize}




\vspace{-0.35cm}
\section{Related Work}
\label{sec:related_work}

\paragraph{Molecular Representations.}
Small molecules are commonly represented as strings such as SMILES~\citep{weininger1988smiles} and SELFIES~\citep{krenn2020self}, three-dimensional point clouds comprising atom types and coordinates, or molecular graphs with atoms as nodes and chemical bonds as edges. Peptides and proteins are typically represented by amino acid sequences, all-atom or backbone coordinates, and residue contact graphs~\citep{jing2020learning}. DNA and RNA are represented using nucleotide sequences, atomic coordinates, or graphs encoding backbone connectivity and base pairing; RNA secondary structures are also commonly described using dot-bracket notation. Some methods further apply predefined rules to decompose molecules into substructures such as rings and bonds, yielding higher-level abstractions~\citep{jin2018junction}. 
These representations differ in their basic units and levels of abstraction, making it difficult to construct a vocabulary shared across molecular classes.
Our method learns a shared structural vocabulary over unified atom-level graphs, combining representational consistency across molecular classes with compact sequences for macromolecules.


\paragraph{Molecular and Biomolecular Foundation Models.}
Existing models typically adopt domain-specific representations, as in Uni-Mol2~\citep{ji2024exploring} for small molecules, ESM3~\citep{hayes2024simulating} for proteins, and Evo~2~\citep{brixi2026genome} for genomes. PocketXMol~\citep{peng2026unified} unifies three-dimensional structure prediction and generation for small molecules and peptides through atomic interactions. LOGOS~\citep{li2026speaking} and BioMatrix~\citep{pei2026biomatrix} extend joint modeling across classes but retain class-specific units and encoding schemes. LOGOS establishes local chemical correspondences by encoding pocket-residue side chains as SMILES, while retaining amino acid sequences and SMILES as distinct symbol systems within a shared language-model vocabulary. BioMatrix combines atom-level small-molecule tokens and residue-level protein tokens in a shared vocabulary, but their separate structural encoders and independent codebooks preserve class-specific boundaries. MolToken represents molecules from all supported domains as atom-level graphs over shared attribute spaces and jointly learns a unified vocabulary through FDDFS serialization and BPE tokenization, establishing unified molecular tokenization and naturally aligning representations across domains without requiring fusion-specific training.

\paragraph{Graph Foundation Models and Graph Serialization.}
Graph foundation models explore graph--text alignment, as in GraphTranslator~\citep{zhang2024graphtranslator} and LLaGA~\citep{chen2024llaga}, as well as sequence-based graph modeling, as in G2PT~\citep{chen2025graph}. Graph serialization often relies on random walks or graph traversals, such as DeepWalk~\citep{perozzi2014deepwalk} and FEuler~\citep{guo2026graph}, but these methods do not guarantee strict reversibility.
Our method builds on \citeauthor{TURAN1984289}'s \citeyearpar{TURAN1984289} reversible planar graph encoding based on spanning-tree traversal and non-tree edge records. We combine two-pass depth-first traversal~\citep{weininger1988smiles} with frequency-guided ordering in a unified serialization scheme for attributed graphs, using the same encoding rules across small molecules and biopolymers to produce strictly reversible sequences.

\paragraph{Neural Scaling Laws.}

Neural scaling laws characterize empirical relationships between model performance, parameter count, training data size, and computation. \citet{kaplan2020scaling} systematically study the scaling behavior of language models, while \citet{hoffmann2022empirical} investigate the optimal allocation of model scale and training data under fixed compute budgets through analyses including IsoFLOP curves. In the molecular domain, Uni-Mol2~\citep{ji2024exploring} explores scaling in small-molecule pretraining, and \citet{cheng2024training} study compute-optimal training of protein language models under different pretraining objectives. 
These studies primarily focus on individual molecular classes. In contrast, our work investigates scaling behavior and compute-optimal training for joint pretraining across molecular classes under a shared representation.



%
%
\vspace{-0.3cm}

\section{Method}
\label{sec:method}
\vspace{-0.2cm}

\subsection{Preliminaries}
\label{sec:preliminaries}
\vspace{+0.05cm}

\paragraph{Attributed graphs.}
An attributed graph is a tuple $G=(V,E,x,z)$. Here $V$ is a finite set of vertices and $E\subseteq\binom{V}{2}$ is a set of edges. A vertex may carry several attributes, each taking values in a finite discrete set $\mathcal{X}_i$, and the vertex attribute set is their product $\mathcal{X}=\prod_i\mathcal{X}_i$; the edge attribute set $\mathcal{Z}=\prod_j\mathcal{Z}_j$ is formed in the same way. The attribute functions $x:V\to\mathcal{X}$ and $z:E\to\mathcal{Z}$ assign one element of $\mathcal{X}$ or $\mathcal{Z}$ to each vertex or edge. Each element of $\mathcal{X}$ or $\mathcal{Z}$ is treated as a single symbol, so two vertices share a symbol only when they agree on every attribute. We write $\mathcal{G}$ for the set of all attributed graphs over given $\mathcal{X}$ and $\mathcal{Z}$.
\begin{figure*}[t]
    \centering
    \includegraphics[width=\textwidth]{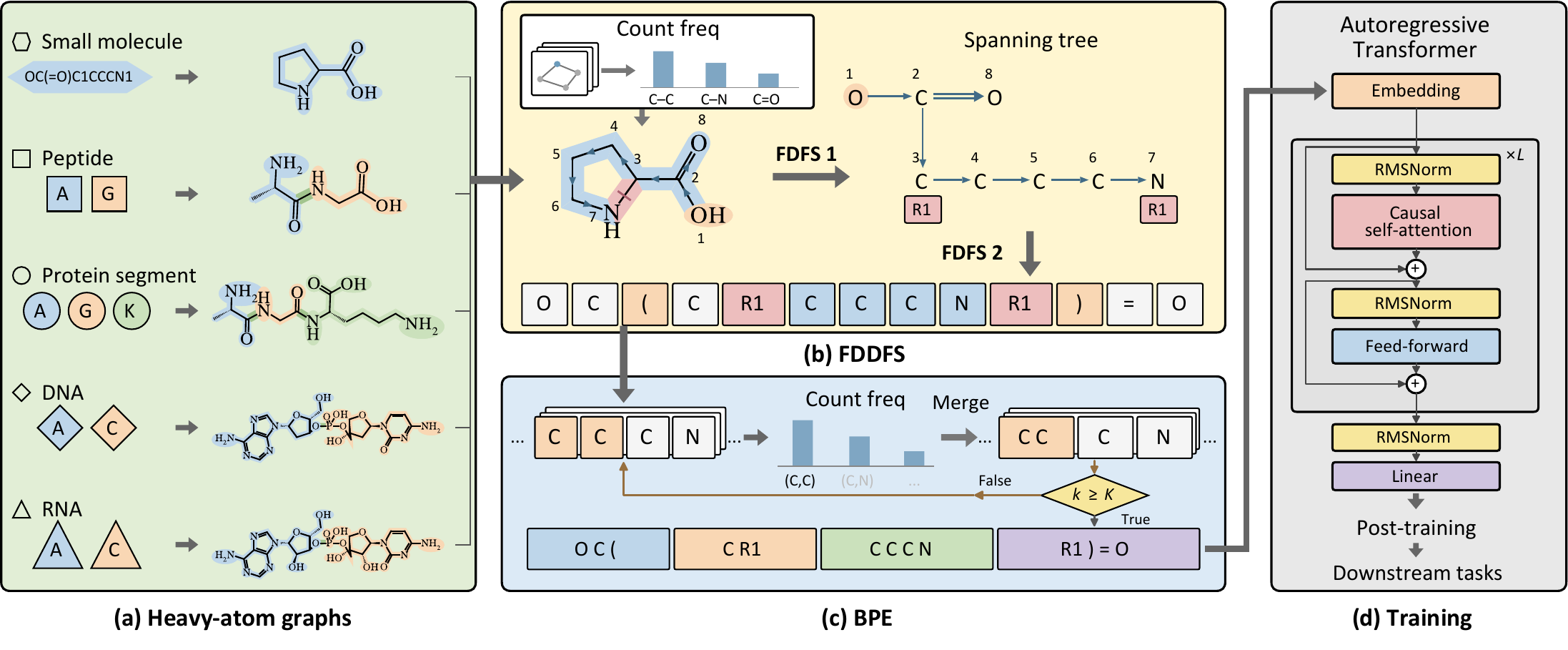}
\vspace{-0.5cm}
    \caption{Overview of MolToken. (a) Molecular inputs are converted into attributed atom-level graphs, with examples from five pretraining domains. (b) In FDDFS, the first Frequency-guided DFS (FDFS) builds spanning trees using corpus frequencies; the second emits reversible sequences with branch and ring markers. (c) BPE repeatedly merges the most frequent adjacent symbol pair, yielding compact sequences and a vocabulary shared across domains. (d) A single Transformer is jointly pretrained via next-token prediction and fine-tuned for downstream tasks.
}
    \label{fig:MolToken-framework}
\end{figure*}

\paragraph{Molecular graphs.}
Let $\mathcal{G}$ be a class of attributed undirected molecular graphs $G=(V,E,x,z)$, where vertices represent atoms and edges represent chemical bonds. The maps $x:V\to\mathcal{X}$ and $z:E\to\mathcal{Z}$ assign vertex and edge attributes, respectively. In this work, we represent small molecules, peptides, proteins, DNA, and RNA as atom-level graphs over the shared attribute spaces $\mathcal{X}=\prod_{i=1}^{6}\mathcal{X}_i$ and $\mathcal{Z}=\prod_{j=1}^{3}\mathcal{Z}_j$. The factors $\mathcal{X}_1,\ldots,\mathcal{X}_6$ are the value sets of atomic number, formal charge, aromaticity, chirality tag, degree, and total valence, respectively; $\mathcal{Z}_1,\ldots,\mathcal{Z}_3$ are those of bond type, aromaticity, and stereochemical tag, respectively.

\paragraph{Strict reversibility.}
Two attributed graphs are isomorphic, written $G_1\cong G_2$, if there exists a bijection $\phi:V_1\to V_2$ such that $\{u,v\}\in E_1$ if and only if $\{\phi(u),\phi(v)\}\in E_2$ for all $u,v\in V_1$, and such that $x_1=x_2\circ\phi$ and $z_1=z_2\circ\hat\phi$, where $\hat\phi(\{u,v\})=\{\phi(u),\phi(v)\}$. Given a finite alphabet $\Sigma$, a serialization encoder $\operatorname{Enc}:\mathcal{G}\to\Sigma^*$ maps a graph to a sequence and is strictly reversible if there is a decoder $\operatorname{Dec}:\Sigma^*\to\mathcal{G}$ with
\begin{equation}
\operatorname{Dec}\bigl(\operatorname{Enc}(G)\bigr)\cong G\qquad\text{for all }G\in\mathcal{G},
\label{eq:strict-reversibility}
\end{equation}
both maps being computable in time polynomial in $|V|$~\citep[Definition~2]{TURAN1984289}. Here $\operatorname{Enc}$ serializes a graph over $\Sigma=\mathcal{X}\,\dot\cup\,\mathcal{Z}\,\dot\cup\,\mathcal{M}$, where $\mathcal{M}$ is a finite set of additional symbols introduced by the serialization scheme.


\vspace{-0.2cm}
\subsection{Unified Molecular Graph Tokenization}
\label{sec:tokenization}
\vspace{-0.2cm}

Figure~\ref{fig:MolToken-framework} summarizes the conversion of molecular
inputs into attributed atom-level graphs, FDDFS sequences, and BPE tokens for autoregressive modeling.
Algorithm~\ref{alg:MolToken-tokenization} specifies the complete procedure from molecular inputs to the learned vocabulary.

\paragraph{Unified graph construction.}
Graph construction is a map $\Gamma:\mathcal{I}\to\mathcal{G}$ (Algorithm~\ref{alg:MolToken-tokenization}, line~\ref{alg-construct}), where $\mathcal{I}$ comprises molecular inputs that can be converted into atom-level graphs in $\mathcal{G}$, regardless of their molecular class or original representation.
Our pretraining corpus covers five domains: small molecules, peptides, proteins, DNA, and RNA.
For these datasets, small molecules are parsed from SMILES with RDKit, while a biopolymer symbol sequence $(a_1,\dots,a_n)$ is assembled from residue graphs $G_{a_1},\dots,G_{a_n}\in\mathcal{G}$ as
\vspace{-0.25cm}
\begin{equation}
\Gamma\bigl((a_1,\dots,a_n)\bigr)=\Bigl(\,\dot{\bigcup_{i=1}^{n}}\,G_{a_i}\Bigr)+\{e_1,\dots,e_{n-1}\},
\label{eq:residue-assembly}
\end{equation}
where $\dot\bigcup$ is the disjoint union of graphs and $e_i$ is the backbone edge that joins residues $i$ and $i+1$, from carbonyl carbon to backbone nitrogen in peptides and from $\mathrm{O3}'$ to $\mathrm{P}$ in nucleic acids. Residue graphs, terminal-group conventions, and worked examples are given in Appendix~\ref{app:graph-construction}.

\begin{algorithm}[ht!]
\caption{Unified molecular graph tokenization}
\label{alg:MolToken-tokenization}
\small
\begin{algorithmic}[1]
\Require training molecules $\mathcal{I}_{\mathrm{tr}}\subseteq\mathcal{I}$, number of merges $K$
\Ensure $\mathcal{F}$, vocabulary $\mathcal{W}$, merge rules $\mathcal{R}$
\State $\mathcal{D}\gets\{\Gamma(m):m\in\mathcal{I}_{\mathrm{tr}}\}$ \label{alg-construct}
\State $\mathcal{F}\gets(f_N,f_E,f_T)$;\ 
\Comment{counts over $\mathcal{D}$} \label{alg-count}
\For{$G=(V,E,x,z)\in\mathcal{D}$}
    \State $\pi_v\gets\operatorname{sort}^{\downarrow}_{\kappa_v}N(v)$,\quad $\forall v\in V$ \Comment{neighbors $N(v)$ by ~\eqref{eq:neighbor-priority}} \label{alg-neighbor}
    \State $A\gets\varnothing$;\ $E_T\gets\varnothing$ \Comment{visited vertices, tree edges}
    \For{$Q\in\mathcal{Q}(G)$} \Comment{connected components}
        \State $r_Q\gets\arg\max_{v\in Q}\bigl(f_N(x(v)),|N(v)|\bigr)$
        \Comment{get start vertex as the tree root} \label{alg-start}
        \State \Call{First}{$r_Q$}     \EndFor
    \State $S_G\gets$ \Call{Second}{$G,E_T,(r_Q)_Q,(\pi_v)_v$} \Comment{Second FDFS} \label{alg-turan}
\EndFor
\State $(\mathcal{W},\mathcal{R})\gets\operatorname{BPE}\bigl(\{S_G\}_{G\in\mathcal{D}},K\bigr)$ \label{alg-bpe}
\State \Return $(\mathcal{F},\mathcal{W},\mathcal{R})$
\Statex
\Function{First}{$v$}  \Comment{DFS based on a given neighbor traversal order}
    \State $A\gets A\cup\{v\}$
    \For{$u\in\pi_v$ with $u\notin A$} \label{alg-first}
        \State $E_T\gets E_T\cup\{\{v,u\}\}$;\ \Call{First}{$u$}
    \EndFor
\EndFunction
\end{algorithmic}
\end{algorithm}
\paragraph{Frequency-guided graph serialization.}
Our serializer follows the spanning-tree/non-tree-edge decomposition of classical graph encodings~\citep{TURAN1984289} and introduces a frequency-guided traversal order. The resulting FDDFS procedure consists of three steps in Algorithm~\ref{alg:MolToken-tokenization}.

\noindent\textbf{(a) Corpus frequency statistics.}
Over the constructed graph corpus $\mathcal D$, we compute $f_N:\mathcal X\to\mathbb N_0$, $f_E:\mathcal Z\to\mathbb N_0$, and $f_T:\mathcal X\times\mathcal Z\times\mathcal X\to\mathbb N_0$, counting vertex attributes, edge attributes, and directed atom--bond--atom triples, respectively (line~\ref{alg-count}). Each undirected edge contributes both orientations to $f_T$. We collect these statistics as $\mathcal F=(f_N,f_E,f_T)$, which is shared across molecular domains.

\noindent\textbf{(b) Traversal order and first FDFS.}
For $G=(V,E,x,z)$, let $N(v)$ denote the neighbors of vertex $v$ and $\mathcal Q(G)$ denote the connected components of $G$. Each neighbor $u\in N(v)$ is assigned the atom–bond–atom triple priority
\begin{equation}
\kappa_v(u)=f_T\bigl(x(v),z(\{v,u\}),x(u)\bigr).
\label{eq:neighbor-priority}
\end{equation}
By sorting $N(v)$ in decreasing order of $\kappa_v$, we obtain the visiting order $\pi_v$ (line~\ref{alg-neighbor}). In each component $Q\in\mathcal Q(G)$, the starting vertex $r_Q$ maximizes $\bigl(f_N(x(v)),\deg(v)\bigr)$ lexicographically, where $\deg(v)=|N(v)|$ (line~\ref{alg-start}).
Starting from component root $r_Q$ of each connected component, the first FDFS follows the prescribed neighbor visitation order $\pi_v$, recursively visiting the unvisited neighbors of each vertex $v$ in this order (line~\ref{alg-first}). This traversal produces a spanning forest $T=(V,E_T)$ covering all vertices.
The tree edges $E_T$ are those traversed when first discovering new vertices, and the remaining edges $E\setminus E_T$ are non-tree edges.

\paragraph{(c) Second FDFS and sequence emission.}
The second FDFS traverses the spanning forest using the same neighbor orders and emits the graph sequence $S_G=\operatorname{Enc}(G)$ (line~\ref{alg-turan}), following the graph encoding scheme of ~\cite{TURAN1984289}. During this traversal, each non-tree edge is represented by a pair of matching ring labels at its two endpoints; for example, the $R1$ symbols in Fig.~\ref{fig:MolToken-framework}(b) mark the corresponding non-tree connection. These labels record edges that are not explicitly traversed in the tree. Branching structures are marked by parentheses at the beginning and end of each branch, while the attribute symbols of visited vertices are emitted along the traversal. These symbols encode the complete graph structure as $S_G$ together. For graphs with multiple connected components, the traversal starts from each component root $r_Q$, with separators inserted between components. Details of the serialization and decoding procedures and theoretical analysis are provided in Appendix~\ref{app:fddfs}.

\begin{figure*}[t]
    \centering
    \includegraphics[width=\textwidth]{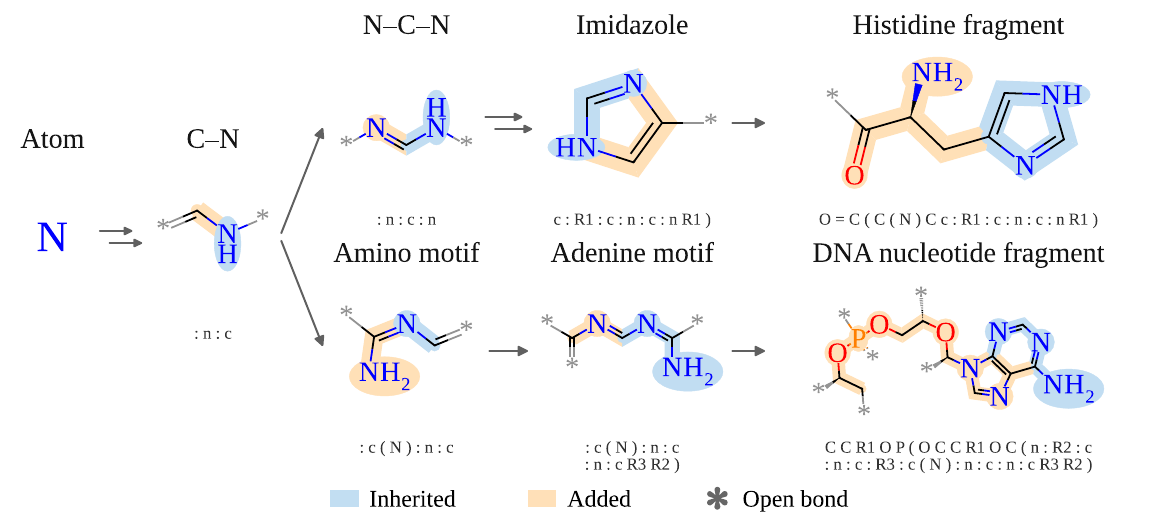}
\vspace{-0.7cm}
    \caption{Hierarchical BPE merges from an atom into amino-acid, nucleotide, and ring fragments.}
    \label{fig:bpe-merge}
\end{figure*}

\paragraph{BPE tokenization.}
In line~\ref{alg-bpe} of Algorithm~\ref{alg:MolToken-tokenization}, BPE initializes the vocabulary with the base symbols used in FDDFS sequences and iteratively merges the most frequent pair of adjacent symbols. The resulting vocabulary $\mathcal W$ and ordered merge rules $\mathcal R$ are shared across domains, encoding recurring fragments as variable-length graph tokens to reduce sequence length.
Figure~\ref{fig:bpe-merge} traces successive merges from a common chemical root into amino-acid, nucleotide, and ring fragments. In molecular context, these tokens correspond to familiar chemical or biological motifs as well as data-driven combinations whose boundaries differ from predefined building blocks.

\vspace{-0.3cm}
\subsection{Pretraining and Scaling Laws}
\label{sec:pretraining-scaling}

\vspace{+0.05cm}
\paragraph{Autoregressive pretraining.}
MolToken uses a decoder-only Transformer trained with per-token negative log-likelihood. Let $\mathcal B=\{\mathbf t^{(j)}\}_{j=1}^{B}$ be a training batch, where $\mathbf t^{(j)}=(t^{(j)}_1,\dots,t^{(j)}_{n_j})$ denotes a token sequence. For a model with parameters $\theta$, the loss is
\begin{equation}
\mathcal L(\theta;\mathcal B)=-\frac{1}{\sum_{j=1}^{B}n_j}\sum_{j=1}^{B}\sum_{i=1}^{n_j}\log p_\theta\!\left(t^{(j)}_i\mid t^{(j)}_1,\dots,t^{(j)}_{i-1}\right),
\label{eq:ar-objective}
\end{equation}
All scaling analyses use the same token-averaged negative log-likelihood.

\paragraph{Cross-domain scaling.}
For a fixed model family and training protocol, $L(N,D)$ denotes the loss of a model with $N$ parameters trained on $D$ tokens. We evaluate it under four settings, written $s\in\{\texttt{1-to-1},\texttt{m-to-m},\texttt{1-to-m},\texttt{m-to-1}\}$ and differing in which domains are trained on and which are evaluated: \emph{one-to-one}, training and evaluation within the same domain; \emph{many-to-many}, joint training with joint evaluation; \emph{one-to-many}, single-domain training with joint evaluation; and \emph{many-to-one}, joint training with evaluation on a single domain. Each setting gives a separate loss surface $L_s(N,D)$.

\paragraph{Compute-optimal scaling.}
Following the IsoFLOP framework of ~\citet{hoffmann2022empirical}, we estimate the optimal allocation of model parameters and training tokens under a fixed compute budget $C=6ND$~\citep{kaplan2020scaling}. For each setting,
\begin{equation}
\bigl(N_s^*(C),D_s^*(C)\bigr)\in\underset{N,D:\,6ND=C}{\arg\min}\;L_s(N,D),\qquad L_s^*(C)=L_s\bigl(N_s^*(C),D_s^*(C)\bigr).
\label{eq:optimal-allocation}
\end{equation}
We fit the optimal scales with power laws and the frontier loss with a semi-logarithmic form,
\begin{equation}
N_s^*(C)\approx K_{N,s}C^{a_s},\qquad D_s^*(C)\approx K_{D,s}C^{b_s},\qquad L_s^*(C)\approx u_s\log_{10}C+v_s,
\label{eq:scaling-relations}
\end{equation}
where $K_{N,s},K_{D,s}$ are scale coefficients, $a_s,b_s$ are allocation exponents, and $u_s,v_s$ are loss-model parameters. The compute constraint forces $a_s+b_s=1$. Parameters are fitted separately for each setting and used to predict the allocation and loss at compute budgets excluded from fitting. Appendix~\ref{app:scaling} gives the estimation procedure and uncertainty quantification.


\vspace{-0.25cm}
\section{Experiments}
\label{sec:experiments}
\vspace{-0.25cm}

We first analyze the sequence compression and context utilization enabled by BPE across molecular domains. Under this shared tokenization, we investigate the predictability of joint-pretraining scaling and compare domain-specific scaling behavior between joint and single-domain pretraining. We further examine whether scaling single-domain pretraining can compensate for limited molecular-domain coverage. Finally, we evaluate downstream adaptation across molecular tasks, with detailed protocols and complete results provided in Appendix~\ref{app:downstream_evaluation}.

\vspace{-0.05cm}
\subsection{Experimental Setup}
\label{sec:experimental_setup}
\vspace{+0.05cm}

\paragraph{Datasets.}
The pretraining corpus covers small molecules, peptides, proteins, DNA, and RNA, comprising approximately $3.23\times10^8$ molecular graphs and $9.90\times10^9$ BPE tokens. All domains use the shared representation and unified vocabulary introduced in Section~3. This corpus size is distinct from the cumulative training token count, which includes repeated passes over the data. Domain composition, data processing, and test splits are detailed in Appendix~\ref{app:datasets}.

\paragraph{Models and training.}
All experiments use the same decoder-only Transformer family. The joint-pretraining scaling suite spans approximately 5.98M--458.08M parameters under a fixed optimization configuration. Following the definitions of parameter count $N$, cumulative training tokens $D$, and compute budget $C$ in Section~\ref{sec:pretraining-scaling}, we conduct IsoFLOP analyses by varying model size and training tokens at fixed compute. Complete model configurations, training hyperparameters, and fitting procedures are provided in Appendices~\ref{app:training_details} and~\ref{app:scaling_analysis}.



\paragraph{Evaluation.}
We evaluate $L_s(N,D)$ under the four settings defined in Section~3: joint pretraining with joint ($s=\texttt{m-to-m}$) or domain-specific ($s=\texttt{m-to-1}$) evaluation, and single-domain pretraining with same-domain ($s=\texttt{1-to-1}$) or joint ($s=\texttt{1-to-m}$) evaluation. All losses are token-averaged negative log-likelihoods. Joint loss aggregates domain losses in proportion to the number of tokens included in loss computation for each domain.
We compare the $\texttt{1-to-1}$ and $\texttt{m-to-1}$ frontiers using $N_s^*(C)$, $D_s^*(C)$, and $L_s^*(C)$ defined in ~\eqref{eq:optimal-allocation}. For joint pretraining, we report both total compute $C$ and the target-domain compute share $r_kC$, where $r_k$ is domain $k$'s share of joint-training tokens. The corresponding target-domain token count is $r_kD_s^*(C)$; this rescaling leaves model size $N_s^*(C)$ and loss $L_s^*(C)$ unchanged. Loss estimation procedures and data-repetition effects are detailed in Appendix~\ref{app:scaling}.



\vspace{-0.1cm}
\subsection{Experimental Results}
\label{sec:experimental_results}

\vspace{-0.1cm}
\subsubsection{Tokenization Analysis}
\label{sec:tokenization-analysis}

\vspace{+0.05cm}
\paragraph{Sequence compression and context utilization.}
BPE substantially compresses molecular graph sequences, allowing a fixed context window to cover more atomic-level structure. It merges frequent subsequences in FDDFS representations, including recurring backbone and local connectivity patterns, while preserving exact graph reconstruction. Across the full corpus, BPE reduces the token count from $7.108\times10^{11}$ to $9.903\times10^9$, corresponding to a corpus-level compression ratio of $71.78\times$. Table~\ref{tab:domain-tokenization} shows larger reductions for biopolymers, particularly DNA and RNA, and a substantial narrowing of the differences in mean sequence length across domains. For the filtered and windowed pretraining records, the 99th-percentile BPE length in every domain falls below the 511-token content budget. By reducing the number of autoregressive predictions required to represent the same molecular graph, this compression makes atom-level modeling more tractable for biopolymers and supports joint pretraining across all domains.

\begin{table}[t]
  \centering
\vspace{-0.45cm}
  \caption{Compression and sequence length across molecular domains.  Counts and lengths exclude EOS and PAD. M denotes $10^6$ and B denotes $10^9$.}
\vspace{+0.05cm}
  \label{tab:domain-tokenization}
  \label{tab:compression-domain}
  \label{tab:domain-lengths}
  \begingroup
  \small
  \setlength{\tabcolsep}{2.5pt}
  \renewcommand{\arraystretch}{1.12}
  \begin{tabular*}{\linewidth}{@{\extracolsep{\fill}}lrrrrrrrr@{}}
    \toprule
    Domain & Records & \multicolumn{2}{c}{Corpus tokens (B)} & Compression Ratio
      & \multicolumn{4}{c}{BPE length (tokens)} \\
    \cmidrule(lr){3-4}\cmidrule(lr){6-9}
      & (M) & FDDFS & BPE & ($\times$) & Mean & Median & P90 & P99 \\
    \midrule
    Small molecule & 92.452  & 5.274   & 0.924 & 5.71   & 10.00 & 8  & 16 & 32  \\
    Peptide        & 0.844   & 0.372   & 0.016 & 22.73  & 19.41 & 13 & 41 & 47  \\
    Protein        & 108.336 & 125.434 & 5.428 & 23.11  & 50.10 & 42 & 79 & 161 \\
    DNA            & 23.561  & 201.054 & 1.332 & 150.94 & 56.53 & 43 & 77 & 79  \\
    RNA            & 98.209  & 378.643 & 2.202 & 171.93 & 22.43 & 19 & 35 & 67  \\
    \bottomrule
  \end{tabular*}
  \endgroup
\end{table}
\vspace{-0.2cm}
\subsubsection{Scaling and Predictability of Joint Pretraining}
\begin{figure}[t]
    \centering
    \includegraphics[width=\linewidth]{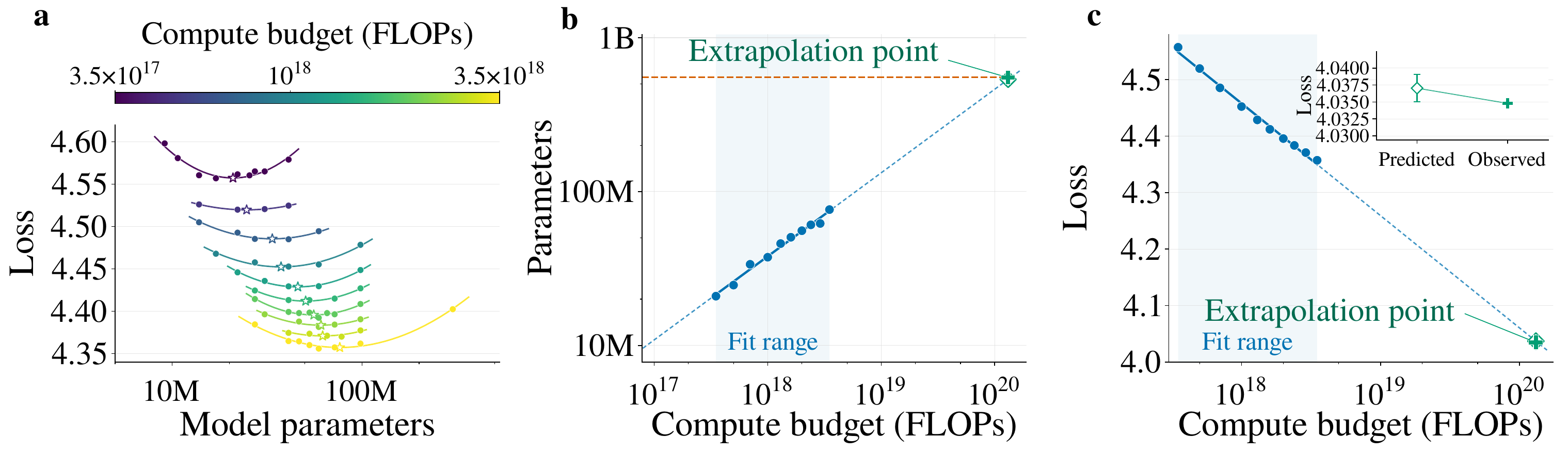}
        \caption{Joint-pretraining scaling and out-of-sample prediction.
    (a) IsoFLOP curves; (b) compute-optimal model size and (c) optimal loss.
    The extrapolated fit in (c) matches the observed loss of a 0.55B-parameter model trained at $37.5\times$ the largest fitting budget (absolute error $2.24\times10^{-3}$).}
    \label{fig:aggregate_scaling}
\end{figure}

\vspace{+0.05cm}
\paragraph{Compute-optimal scaling.}
Figure~\ref{fig:aggregate_scaling}(a) shows that optimal loss decreases with compute, while the optimal configurations shift toward larger models and more training tokens. For joint pretraining, the compute-optimal allocation exhibits approximately balanced growth between model capacity and training data, with the fitted exponents indicating a near-equal allocation of additional compute to the two factors. The model-size scaling relation provides a strong fit to the observed optima ($R^2=0.987$; Figure~\ref{fig:aggregate_scaling}(b)), and optimal loss decreases approximately linearly with $\log_{10}C$ ($R^2=0.993$; Figure~\ref{fig:aggregate_scaling}(c)). Across the $\texttt{m-to-m}$, $\texttt{1-to-1}$, and $\texttt{m-to-1}$ settings, the fitted scaling relations show similar compute-optimal trends, with differences in the allocation patterns across training settings (Table~\ref{tab:scaling-all-settings}). Uncertainty estimates and test-set robustness checks are also provided in Appendix~\ref{app:scaling}.

\paragraph{Out-of-sample prediction.}
Using the fitted $\texttt{m-to-m}$ loss relation summarized in Table~\ref{tab:scaling-all-settings}, we predict a loss of 4.0370 for the 0.55B model at approximately $37.5\times$ the largest fitting budget. The observed loss is 4.0348, giving an absolute prediction error of approximately $2.24\times10^{-3}$ (Figure~\ref{fig:aggregate_scaling}(c)). This experiment evaluates out-of-sample loss prediction at a configuration selected using the fitted scaling relations. Detailed prediction procedures and error analysis are provided in Appendix~\ref{app:scaling_validation}.

\vspace{-0.05cm}
\label{sec:joint_scaling_predictability}

\vspace{-0.25cm}
\subsubsection{Domain-Specific Scaling and Joint Pretraining}
\label{sec:domain_scaling_joint_pretraining}
\vspace{+0.05cm}
\vspace{+0.05cm}

\begin{figure}[t]
    \centering
    \includegraphics[width=\linewidth]{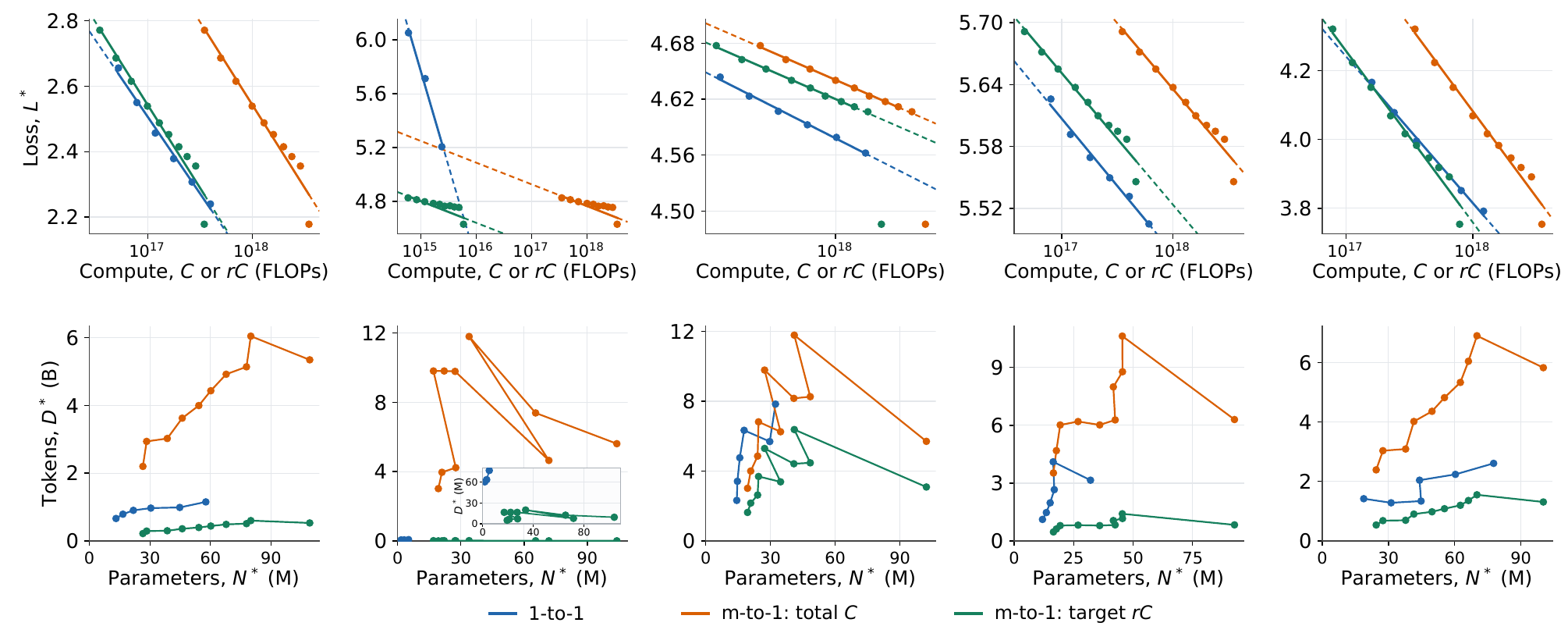}
\vspace{-0.4cm}
    \caption{Single-domain and joint-pretraining frontiers for small molecules, peptides, proteins, DNA, and RNA (left to right).
    Top: loss frontiers. Bottom: optimal model--data configurations.
    Joint training uses total $(C,D_s^*(C))$ or target-domain-normalized $(r_kC,r_kD_s^*(C))$ accounting.}
    \label{fig:cross_domain_frontiers}
\end{figure}

\paragraph{Target-domain data efficiency and trade-offs.}
Joint pretraining reduces the target-domain data needed to reach a given loss, most clearly for peptides. For peptides, which account for only 0.17\% of joint-training tokens, joint pretraining attains domain-specific loss at or below the single-domain frontier (top row of Figure~\ref{fig:cross_domain_frontiers}) while using fewer target-domain tokens $r_kD$ than single-domain pretraining (bottom row), with the remaining training data drawn from other domains. Small molecules and RNA show the same pattern over part of the compute range. The size of this benefit differs across domains: for proteins and DNA, the single-domain frontier lies below the target-domain-normalized joint frontier over their overlapping compute range (top row). Details of the target-domain-normalized accounting are given in Appendix~\ref{app:cross_domain_comparison}.

\paragraph{Domain-specific scaling.}
The $\texttt{1-to-1}$ and $\texttt{m-to-1}$ fits in Table~\ref{tab:scaling-all-settings} show decreasing optimal loss and power-law growth in compute-optimal model size across all five molecular domains over the evaluated range. Complete IsoFLOP curves and fitting diagnostics are provided in Appendix~\ref{app:domain_scaling}.

\begin{figure}[t]
    \centering
\vspace{-0.2cm}
    \includegraphics[width=\linewidth]{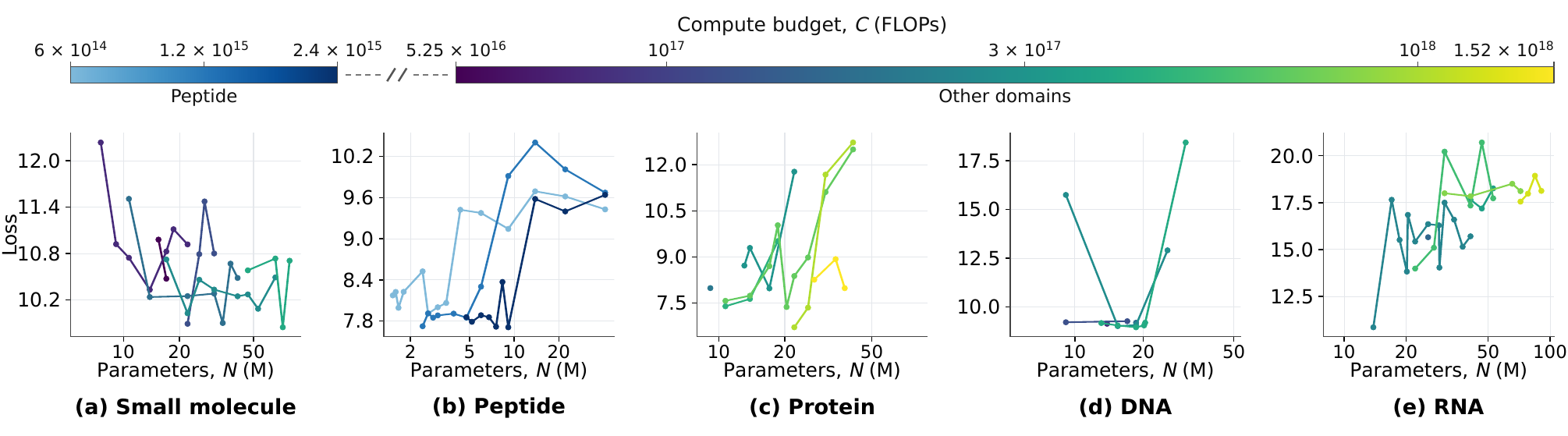} 
\vspace{-0.4cm}
    \caption{Joint loss of single-domain pretrained models.
    Panels indicate training domains; colors denote compute budgets.
    Increasing the compute budget does not consistently reduce joint loss.}
    \label{fig:single_to_all}
\end{figure}

\vspace{-0.2cm}
\subsubsection{Molecular-Domain Diversity and Joint Modeling}
\label{sec:molecular_domain_diversity}
\vspace{+0.05cm}
\vspace{+0.05cm}

\paragraph{Joint performance of single-domain models.}
With more training compute, single-domain models achieve lower in-domain loss, while joint loss improves little and can even increase. The $\texttt{1-to-1}$ fits show that the optimal in-domain loss decreases with compute in all five domains (Table~\ref{tab:scaling-all-settings}). 
In contrast, joint evaluation ($\texttt{1-to-m}$) shows that increasing compute for single-domain pretrained models yields only limited reductions in joint loss (Figure~\ref{fig:single_to_all}).
In some configurations, joint loss even increases as compute grows (RNA panel of Figure~\ref{fig:single_to_all}): for the 41M-parameter RNA model, raising the compute budget from $2.4\times10^{17}$ to $8.1\times10^{17}$ FLOPs reduces its in-domain loss from 4.084 to 3.858 but increases its joint loss from 15.706 to 17.844 (Table~\ref{tab:pub-rna-example}).



\paragraph{Limitation of class-restricted pretraining.}
Within the evaluated range, scaling single-domain pretraining cannot compensate for restricted molecular-domain coverage, because the joint loss of single-domain models doesn't scale with compute. 
In most panels of Figure~\ref{fig:single_to_all}, the curves for larger compute budgets do not lie consistently below those for smaller budgets. By contrast, under joint pretraining on five domains, the IsoFLOP curves in Figure~\ref{fig:aggregate_scaling}(a) shift downward as compute grows.
\begin{table}[t]
    \centering
\vspace{-0.2cm}
    \caption{Results on three representative downstream datasets. The best scores are shown in \textbf{bold}, the second-best are \underline{underlined}. A dash (“—”) indicates task inputs not supported by the baseline.}
    \label{tab:downstream_results}
    \begingroup
    \small
    \setlength{\tabcolsep}{2pt}
    \begin{tabular*}{\linewidth}{@{\extracolsep{\fill}}lrrrrrrr@{}}
        \toprule
        Model
        & \multicolumn{4}{c}{MOSES}
        & \multicolumn{1}{c}{RAbD}
        & \multicolumn{2}{c}{TCR External-13} \\
        \cmidrule(lr){2-5}
        \cmidrule(lr){6-6}
        \cmidrule(lr){7-8}
        & \shortstack{Validity$\uparrow$}
        & \shortstack{Unique$\uparrow$}
        & \shortstack{Novelty$\uparrow$}
        & \shortstack{FCD/TestSF$\downarrow$}
        & \shortstack{AAR (\%)$\uparrow$}
        & \shortstack{Rec. $\ge90\%$ $\uparrow$}
        & \shortstack{GIANA$\uparrow$} \\
        \midrule
        \shortstack[l]{VAE}
            & 0.9767 & 0.9984 & 0.6949 & \textbf{0.5670}
            & --- & --- & --- \\
        \shortstack[l]{DiGress}
            & 0.8572 & \textbf{1.000} & \underline{0.9503} & 1.193
            & --- & --- & --- \\
        \shortstack[l]{DisCo-GT}
            & 0.8834 & \textbf{1.000} & \textbf{0.9773} & 1.438
            & --- & --- & --- \\
        \shortstack[l]{RefineGNN}
            & --- & --- & --- & ---
            & 34.81 & --- & --- \\
        \shortstack[l]{TCRT5}
            & --- & --- & --- & ---
            & --- & \textbf{3.462} & \textbf{8.000} \\
        \shortstack[l]{TCRT5 FT}
            & --- & --- & --- & ---
            & --- & 3.077 & \underline{6.462} \\
        \shortstack[l]{BioMatrix-1.7B-SFT}
            & \underline{0.9980} & 0.9990 & 0.8377 & 1.950	
            & 23.71 & --- & --- \\
        \shortstack[l]{BioMatrix-4B-SFT}
            & \textbf{0.9994} & 0.9988 & 0.7949 & 1.950
            & 21.22 & --- & --- \\
        \midrule
        MolToken-0.55B
            & 0.9766 & \underline{0.9992} & 0.8402 & 0.5963
            & \textbf{38.28} & 2.692 & 2.231 \\
        MolToken-1.44B
            & 0.9855 & \underline{0.9992} & 0.8206 & \underline{0.5850}
            & \underline{37.69} & \underline{3.154} & 3.077 \\
        \bottomrule
    \end{tabular*}
    \par\vspace{2pt}
    \endgroup
\end{table}

\vspace{-0.25cm}
\subsubsection{Downstream Evaluation}
\label{sec:downstream_evaluation}
\vspace{-0.2cm}

We evaluate MolToken through supervised fine-tuning using its shared molecular representation, vocabulary, and pretrained backbone. Table~\ref{tab:downstream_results} presents representative comparisons with VAE~\citep{polykovskiy2020molecular}, DiGress~\citep{vignac2023digress}, and DisCo-GT~\citep{xu2024discrete} for unconditional small-molecule generation on MOSES. We compare with RefineGNN~\citep{jin2022iterative} for antibody CDR-H3 completion on RAbD~\citep{adolf2018rosettaantibodydesign}, and with TCRT5 and TCRT5 FT~\citep{karthikeyan2025conditional} for pMHC-conditioned CDR3$\beta$ generation on TCR External-13. BioMatrix~\citep{pei2026biomatrix} is also included on MOSES and RAbD. Overall, MolToken achieves competitive downstream performance across molecular generation and sequence design. Experimental configurations, adaptation protocols, data-overlap analyses, and complete results for all downstream tasks are provided in Appendix~\ref{app:downstream_evaluation}.

\vspace{-0.36cm}
\section{Conclusion}
\label{sec:conclusion}
\vspace{-0.3cm}

We introduced MolToken, a molecular foundation model that unifies small molecules and biopolymers through atom-level graphs, strictly reversible FDDFS serialization, and shared BPE tokenization. Scaling laws fitted at small compute budgets predict the optimal model size and loss, and we verify the predicted loss at 37.5 times the largest fitting budget. Cross-domain analyses reveal domain-dependent benefits and trade-offs of joint training and suggest that, within the evaluated range, scaling single-domain pretraining cannot substitute for broader molecular-domain coverage. We also achieve competitive performance on downstream tasks spanning multiple molecular domains.
Future work will extend MolToken to accept natural-language conditions within the same framework. We further plan to improve the parallel efficiency of BPE tokenization, scale up pretraining, and broaden downstream evaluation.

\newpage
\section*{AI Use Statement}

AI tools assisted manuscript organization, drafting, and language editing. The authors retain full responsibility for the accuracy and integrity of this work.

\section*{Ethics Statement}

Applications of MolToken should include safeguards against chemical and biological misuse. Generated molecules require independent assessment of safety and suitability before experimental or practical use.




\bibliography{iclr2027_conference}
\bibliographystyle{iclr2027_conference}

\clearpage

%
%

\clearpage
\newpage
\centerline{\LARGE Appendix}
\appendix
\newcolumntype{Y}{>{\raggedright\arraybackslash}X}
\newtheorem{appendixproposition}{Proposition}[section]

\numberwithin{equation}{section}
\numberwithin{figure}{section}
\numberwithin{table}{section}
\numberwithin{algorithm}{section}
\section{Data and Pretraining Details}
\label{app:pretraining}

All pretraining experiments use the same heavy-atom graph representation, FDDFS serialization rules, and BPE vocabulary. Model size, training volume, and domain composition vary across experimental settings.

\subsection{Pretraining corpus}
\label{app:datasets}

\paragraph{Composition.}
The corpus comprises small molecules, peptides, proteins, DNA, and RNA. Normalization yields 440,160,253 records; cleaning and deduplication retain 324,754,740 records, of which 323,402,911 can be converted to the supported heavy-atom graphs. Table~\ref{tab:pub-sources} lists their sources and counts. For long biological sequences, a record is a sequence window rather than an entire macromolecule.

\begin{table}[!htbp]\centering\small
\caption{Pretraining sources and numbers of successfully constructed graphs.}\label{tab:pub-sources}
\begin{tabularx}{\linewidth}{lYr}\toprule
Domain & Sources & Records\\\midrule
Small molecule & ChEMBL 36; PubChem & 92,452,053\\
Peptide & PepBenchmark; SwissProt-derived sequences & 844,090\\
Protein & UniRef50; SwissProt & 108,336,213\\
DNA & RefSeq bacterial, archaeal, fungal, and viral sequences & 23,561,409\\
RNA & RNAcentral; Rfam & 98,209,146\\\midrule
Total & & 323,402,911\\\bottomrule
\end{tabularx}
\end{table}

\paragraph{Cleaning and windowing.}
Small molecules are converted to canonical isomeric SMILES with RDKit. We retain single-component molecules with 3--128 heavy atoms and supported elements. Biological sequences are uppercased, and T is converted to U in RNA. Protein windows contain 64, 128, or 256 residues, with half-window strides and at most eight windows per source sequence. Peptides contain 5--80 residues, with at most one window per source sequence. DNA windows contain 128 or 256 nucleotides with stride 256. RNA windows contain 64, 128, or 256 nucleotides, with half-window strides and at most 16 windows per source sequence. No single base may constitute more than 0.8 of a DNA or RNA window. The supplementary Rfam sources comprise RF00001, RF00005, RF00017, and RF00026.

Exact normalized sequences are deduplicated within each domain, including duplicates across sources in that domain. Identical letter strings in different domains are not treated as identical inputs: for example, A denotes different chemical units in proteins and DNA. This procedure performs exact sequence deduplication.

\paragraph{Tokenizer construction and model-training splits.}
The frequency guide and BPE vocabulary are constructed from the five-domain unlabeled corpus and then frozen. FDDFS frequency statistics cover all 323,402,911 graphs, including records originally tagged as training, validation, and test during preprocessing: 320,192,388, 1,606,385, and 1,604,138 records, respectively. 

Joint pretraining holds out one sequence in every 1,000 according to sequence index and uses the remaining records for gradient updates. The complete corpus contains 9,902,656,060 BPE content tokens, or 10,226,058,971 tokens after appending EOS to each record. The training portion contains 10,215,832,909 tokens before length truncation. In compute accounting, $D$ counts cumulative training input tokens, including EOS and repeated presentations but excluding PAD. Single-domain training and cross-domain evaluation use separately fixed domain splits, described in Appendix~\ref{app:full_mixture}.

\subsection{Architecture and optimization}
\label{app:training_details}

\paragraph{Compute resources.}
Model training in this study used a total of 24 NVIDIA H200 GPUs.

\paragraph{Architecture.}
All models are randomly initialized decoder-only Transformers with causal self-attention, grouped-query attention, RMSNorm, and rotary positional embeddings. Input embeddings and output projections share weights. The pretraining vocabulary contains 17,207 entries. Table~\ref{tab:architectures} lists the 20 architectures used in the joint-pretraining scaling experiments and the two downstream backbones. Parameter count $N$ includes embeddings, with shared weights counted once.
\begin{table}[!htbp]\centering\footnotesize
\caption{Twenty joint-pretraining scaling architectures and the two downstream backbones (last two rows). Attention head dimension is 128 throughout.}\label{tab:architectures}
\begin{tabular}{lrrrrr}\toprule
Parameters (M) & $d_{\rm model}$ & $d_{\rm FFN}$ & Layers & Q heads & KV heads\\\midrule
5.979136 & 256 & 768 & 2 & 2 & 1\\
7.553024 & 256 & 768 & 4 & 2 & 1\\
9.126912 & 256 & 768 & 6 & 2 & 1\\
10.700800 & 256 & 768 & 8 & 2 & 1\\
13.848576 & 256 & 768 & 12 & 2 & 1\\
16.996352 & 256 & 768 & 16 & 2 & 1\\
22.097664 & 384 & 1152 & 9 & 3 & 1\\
25.539840 & 384 & 1152 & 11 & 3 & 1\\
27.260928 & 384 & 1152 & 12 & 3 & 1\\
30.703104 & 384 & 1152 & 14 & 3 & 1\\
41.029632 & 384 & 1152 & 20 & 3 & 1\\
46.571520 & 512 & 1536 & 12 & 4 & 2\\
52.865024 & 512 & 1536 & 14 & 4 & 2\\
59.158528 & 512 & 1536 & 16 & 4 & 2\\
65.452032 & 512 & 1536 & 18 & 4 & 2\\
71.745536 & 512 & 1536 & 20 & 4 & 2\\
78.039040 & 512 & 1536 & 22 & 4 & 2\\
98.168832 & 768 & 2304 & 12 & 6 & 3\\
300.773376 & 1024 & 3072 & 18 & 16 & 8\\
458.080256 & 1024 & 3072 & 28 & 16 & 8\\
552.473088 & 1024 & 3072 & 34 & 16 & 8\\
1444.649984 & 2048 & 6144 & 28 & 16 & 8\\
\bottomrule\end{tabular}\end{table}

Both downstream backbones also use RoPE with base $10^6$, attention dropout 0, and RMSNorm epsilon $10^{-6}$, and are randomly initialized.

\begin{table}[!htbp]\centering\small
\caption{Optimization settings for joint-pretraining scaling experiments, shared across model sizes.}\label{tab:pub-optimization}
\begin{tabularx}{\linewidth}{lY}\toprule
Setting & Value\\\midrule
Optimizer & AdamW; $(\beta_1,\beta_2)=(0.9,0.95)$; $\epsilon=10^{-8}$\\
Peak learning rate & $2\times10^{-4}$\\
Schedule & 3\% linear warmup, then cosine decay to 10\% of the peak\\
Weight decay & 0.1\\
Gradient clipping & Global norm 1.0\\
Effective batch & 6,144 sequences\\
Maximum context & 512 tokens\\
Precision and seed & BF16; 42\\\bottomrule
\end{tabularx}
\end{table}

\paragraph{Sequence organization and loss.}
Each molecular sequence retains at most 511 BPE content tokens, followed by EOS and padding to length 512. Following the notation in ~\eqref{eq:ar-objective}, $\mathbf t^{(j)}=(t^{(j)}_1,\ldots,t^{(j)}_{n_j})$ denotes the non-padding token sequence, where $n_j$ includes EOS. Block-diagonal causal attention prevents attention across sample boundaries. Autoregressive supervision covers positions $i=1,\ldots,n_j$, including EOS, while PAD positions are excluded from the loss. For a batch $\mathcal B$ of $B$ sequences, $\mathcal L(\theta;\mathcal B)$ is computed by summing the negative log-likelihood over all supervised positions and dividing by $\sum_{j=1}^{B}n_j$, as defined in ~\eqref{eq:ar-objective}. Natural logarithms give the loss in nats/token. Test loss is computed for a fixed model using this objective, while training loss is estimated from terminal training logs as described in Appendix~\ref{app:loss_estimation}. Length statistics are provided in Appendix~\ref{app:compression}.

\paragraph{Compute budgets.}
Training FLOPs are estimated by $C=6ND$, following ~\citet{hoffmann2022empirical}. Training stops at a discrete optimizer step when the input-token budget is reached. Fits use the target compute budget, with $D^*=C/(6N^*)$. This approximation omits some attention computation and implementation overhead.

\paragraph{Larger pretrained models.}
The 0.55B and 1.44B models contain 552,473,088 and 1,444,649,984 parameters, respectively. Both consume 39,571,656,240 training input tokens. The former is configured from the compute-optimal relation and used for the loss-extrapolation test in Figure~\ref{fig:aggregate_scaling}(c); the latter supports the downstream capacity comparison. Their final training losses are 4.034795 and 3.897028. Both training volumes remain below the four-pass cap of approximately 40.863B tokens.

\subsection{Training--evaluation settings and domain shares}
\label{app:accounting}

The four settings and their loss sources are described in Appendix~\ref{app:loss_estimation}. The domain shares $r_k$ used in Figure~\ref{fig:cross_domain_frontiers} are pooled from logged joint-training input-token counts, including EOS and excluding PAD (Table~\ref{tab:pub-domain-share}). Test-mixture weights use effective prediction positions.

\begin{table}[!htbp]\centering\small
\caption{Domain shares of joint-pretraining input tokens.}\label{tab:pub-domain-share}
\begin{tabular}{lrrrrr}\toprule
Domain & Small molecule & Peptide & Protein & DNA & RNA\\\midrule
$r_k$ & 9.9410\% & 0.1685\% & 54.1374\% & 13.2561\% & 22.4970\%\\\bottomrule
\end{tabular}
\end{table}
For domain $k$, we map a joint-training configuration as
\begin{equation}
(C,N,D,L)\longmapsto(r_kC,N,r_kD,L).
\label{eq:pub-accounting}
\end{equation}

\FloatBarrier
\section{Graph Construction and FDDFS Subroutines}
\label{app:fddfs}

The construction map $\Gamma$ converts a molecular input into an attributed graph $G=(V,E,x,z)$, which FDDFS serializes into base symbols. Encoding and decoding preserve the stored node attributes, edge attributes, and connectivity; Figure~\ref{fig:MolToken-framework}(a,b) illustrates the pipeline. Algorithm~\ref{alg:MolToken-tokenization} in the main text provides the overall procedure and the first traversal, \textsc{First}. Here we specify deterministic ordering, expand the omitted \textsc{Second} routine, and give its inverse decoder.

\subsection{Unified heavy-atom graphs}
\label{app:graph-construction}

All five domains share the node-attribute space $\mathcal X$ and edge-attribute space $\mathcal Z$, rather than using domain-specific atom alphabets. A complete attribute tuple defines one base symbol (Table~\ref{tab:pub-attributes}). Graphs are simple and undirected, potentially with multiple connected components. Hydrogen atoms are not separate nodes; three-dimensional coordinates and noncovalent contacts are not represented.

\begin{table}[!htbp]\centering\small
\caption{Shared graph attributes. Tuple order is fixed.}\label{tab:pub-attributes}
\begin{tabularx}{\linewidth}{lY}\toprule
Object & Attributes\\\midrule
Node $x(v)$ & Atomic number, formal charge, aromaticity, chirality tag, degree, total valence\\
Edge $z(e)$ & Bond type, aromaticity, stereochemical tag\\\bottomrule
\end{tabularx}
\end{table}

\paragraph{Small molecules.}
RDKit parses SMILES into heavy atoms and bonds, from which the attributes in Table~\ref{tab:pub-attributes} are extracted. Multiple retained connected components are separated by a component delimiter in one sequence.

\paragraph{Peptides and proteins.}
The 20 standard L-amino acids are expanded using RDKit-derived residue templates and assembled directly as graphs, without a full-sequence SMILES intermediate. Consecutive residues are linked by a peptide bond between the preceding carbonyl carbon and the following backbone nitrogen. The first residue uses a free-N-terminal template, while internal residues use chain-internal templates. Monomer terminal oxygen atoms are removed during assembly, and one OXT is added at the chain terminus. Thus, each residue graph $G_{a_i}$ reflects its chain position; free-monomer terminal groups are not retained at every residue.

\paragraph{DNA and RNA.}
Nucleotide templates distinguish monomers, first, internal, and last positions. Consecutive units are linked through O3$'$ and P. DNA uses ACGT and deoxyribose; RNA uses ACGU and ribose. No additional phosphate caps are added at the 5$'$ or 3$'$ ends, so a standard linear chain of length $l$ has $l-1$ linking phosphorus atoms. Windows are constructed independently, with no bonds between different windows.

\begin{table}[!htbp]\centering\small
\caption{Short-chain construction examples. Peptides and proteins share amino-acid templates.}\label{tab:pub-graph-examples}
\begin{tabular}{llrr}\toprule
Domain & Sequence & Heavy atoms & Undirected bonds\\\midrule
Peptide/protein & AG & 10 & 9\\
DNA & AC & 37 & 41\\
RNA & AC & 39 & 43\\\bottomrule
\end{tabular}
\end{table}

\subsection{Frequency guide and deterministic ordering}

The frozen guide $\mathcal F=(f_N,f_E,f_T)$ counts node attributes, edge attributes, and directed atom--bond--atom patterns. Each undirected edge contributes a pattern in both directions. Counts are pooled across domains, rather than normalized separately within each domain.

Let $\ell(x(v))$ be a fixed atom label derived from the attributes, and let $\iota(v)$ be the input vertex index. A component root maximizes the lexicographic key
\begin{equation}
K_{\rm root}(v)=\bigl(f_N(x(v)),\deg(v),\ell(x(v)),-\iota(v)\bigr).
\end{equation}
Components are ordered by decreasing root key. The key for a neighbor $u$ of $v$ is
\begin{equation}
\begin{split}
K_v(u)=\bigl(&f_T(x(v),z(\{v,u\}),x(u)),\ f_E(z(\{v,u\})),\\[-2pt]
&f_N(x(u)),\ \ell(x(u)),\ -\iota(u)\bigr).
\end{split}
\label{eq:pub-neighbor-key}
\end{equation}
Local-pattern frequency is the primary criterion; the remaining terms deterministically break ties.

\paragraph{Branches and the main continuation.} 
The neighbor visiting order is
\begin{equation}
\begin{aligned} 
\pi_v &= \operatorname{sort}^{\downarrow}_{K_v} N(v). 
\end{aligned} 
\end{equation} 
The first FDFS scans neighbors in this order and skips visited vertices. The second FDFS preserves the resulting tree-child order, enclosing all but the last child subtree in parentheses and treating the last child as an unparenthesized continuation.

\subsection{Second FDFS: ring events and sequence emission}

The default edge attribute is $z_0=\arg\max_z f_E(z)$, which is $(1,0,0)$ for an ordinary single bond in these experiments. Nodes are always emitted. Edges with attribute $z_0$ omit their edge symbol; all others emit the complete edge tuple. Table~\ref{tab:pub-grammar} specifies readable symbols; the model processes the corresponding integer IDs.

\begin{table}[!htbp]\centering\small
\caption{FDDFS grammar. Ring indices are occupied only while open.}\label{tab:pub-grammar}
\begin{tabularx}{\linewidth}{lY}\toprule
Symbol & Meaning\\\midrule
$\mathrm{Atom}[x]$ & Create a vertex with attribute $x$\\
$\mathrm{Bond}[z]$ & Set a nondefault attribute for the next tree edge or ring opening\\
$(\,,\,)$ & Enter a branch; return to its parent\\
$R_j$ & Open or close non-tree edge index $j$\\
$\mathrm{SEP}$ & End a component without adding a cross-component edge\\\bottomrule
\end{tabularx}
\end{table}

\paragraph{Complete encoder.}
Algorithm~\ref{alg:fddfs-encode} combines the first traversal of Algorithm~\ref{alg:MolToken-tokenization} with \textsc{Second} in Algorithm~\ref{alg:pub-fddfs-second}. It uses the keys $K_{\mathrm{root}}$ and $K_v$ defined in the preceding subsection. Let $\rho=(r_1,\ldots,r_c)$ be the ordered component roots, where $c=|\mathcal Q(G)|$. The visited set $A$, tree-edge set $E_T$, discovery map $\tau$, and ordered child lists $\chi=(\chi_v)_{v\in V}$ are shared by all calls to \textsc{First} within one invocation of \textsc{Encode}; the neighbor lists $(\pi_v)_{v\in V}$ remain fixed. The map $\tau$ is initially empty and records one-based discovery indices. We use $\langle\rangle$ for an empty sequence and $\Vert$ for concatenation. Iteration over a sequence follows its stored order. The main-text algorithm uses a compact interface for the second traversal; the complete encoder below explicitly records the discovery order $\tau$ and ordered tree-child lists $\chi$ and passes them, together with $\mathcal F$ and $z_0$, to \textsc{Second}.

\begin{algorithm}[t]
\caption{\textsc{Encode}: FDDFS graph serialization}
\label{alg:fddfs-encode}
\small
\begin{algorithmic}[1]
\Require Supported graph $G=(V,E,x,z)$; fixed guide $\mathcal F=(f_N,f_E,f_T)$
\Ensure FDDFS base-symbol sequence $S_G=\operatorname{Enc}(G)$

\Function{Encode}{$G,\mathcal F$}
    \State $z_0\gets\arg\max_{z\in\mathcal Z} f_E(z)$
    \State $A\gets\varnothing$; $E_T\gets\varnothing$; $\tau\gets\varnothing$
    \ForAll{$v\in V$}
        \State $\pi_v\gets\operatorname{sort}^{\downarrow}_{K_v}N(v)$
        \State $\chi_v\gets\langle\rangle$
    \EndFor
    \ForAll{$Q\in\mathcal Q(G)$}
        \State $r_Q\gets\arg\max_{v\in Q}K_{\mathrm{root}}(v)$
    \EndFor
    \State $\rho\gets\operatorname{sort}^{\downarrow}_{K_{\mathrm{root}}}\{r_Q:Q\in\mathcal Q(G)\}$
    \For{$i=1,\ldots,|\rho|$}
        \State \Call{First}{$r_i$}
    \EndFor
    \State $S_G\gets$ \Call{Second}{$G,E_T,\rho,\tau,\chi,\mathcal F,z_0$}
    \State \Return $S_G$
\EndFunction

\Statex
\Procedure{First}{$v$}
    \State $A\gets A\cup\{v\}$; $\tau(v)\gets|A|$
    \For{$u\in\pi_v$}
        \If{$u\notin A$}
            \State $E_T\gets E_T\cup\{\{v,u\}\}$
            \State $\chi_v\gets\chi_v\mathbin\Vert\langle u\rangle$
            \State \Call{First}{$u$}
        \EndIf
    \EndFor
\EndProcedure
\end{algorithmic}
\end{algorithm}

\paragraph{Non-tree edges.}
Each non-tree edge opens at its earlier-discovered endpoint and closes at its later-discovered endpoint. Opening allocates the smallest free index, emits any nondefault edge attribute, and emits $R_j$. Closing emits the same $R_j$ and frees that index. At a vertex, all openings precede all closings; each group uses frequency-priority order. Algorithm~\ref{alg:pub-fddfs-second} constructs opening and closing lists $O_v,C_v$, and Algorithm~\ref{alg:pub-fddfs-emit} emits the ordered subtrees. Here $\operatorname{other}(e,v)$ is the other endpoint of $e$, and $\Vert$ denotes concatenation. The active map $\eta:e\mapsto j$, output $S$, graph, and ordered forest are shared by recursive calls. Deleting $\eta[e]$ frees $j$. Excluding a non-tree edge from the tree traversal does not discard it: its attributes and endpoints are retained by paired ring markers.

\begin{algorithm}[t]
\caption{\textsc{Second}: construct ring events and serialize components}
\label{alg:pub-fddfs-second}
\small
\begin{algorithmic}[1]
\Require $G=(V,E,x,z)$, $E_T$, $\rho$, $\tau$, $\chi$, $\mathcal F$, $z_0$
\Ensure FDDFS base-symbol sequence $S_G$
\Function{Second}{$G,E_T,\rho,\tau,\chi,\mathcal F,z_0$}
  \State $O_v\gets\varnothing$, $C_v\gets\varnothing$ for all $v\in V$
  \ForAll{$e=\{u,w\}\in E\setminus E_T$}
    \If{$\tau(u)>\tau(w)$}
      \State $(u,w)\gets(w,u)$
    \EndIf
    \State $O_u\gets O_u\cup\{e\}$; $C_w\gets C_w\cup\{e\}$
  \EndFor
  \ForAll{$v\in V$}
    \State $O_v\gets\operatorname{sort}^{\downarrow}_{e\mapsto K_v(\operatorname{other}(e,v))}O_v$
    \State $C_v\gets\operatorname{sort}^{\downarrow}_{e\mapsto K_v(\operatorname{other}(e,v))}C_v$
  \EndFor
  \State $S\gets\langle\rangle$; $\eta\gets\varnothing$
  \For{$i=1,\ldots,|\rho|$}
    \If{$i>1$}
      \State $S\gets S\Vert\langle\mathrm{SEP}\rangle$
    \EndIf
    \State \Call{Emit}{$r_i$} \Comment{Algorithm~\ref{alg:pub-fddfs-emit}}
  \EndFor
  \State \Return $S$
\EndFunction
\end{algorithmic}
\end{algorithm}

\begin{algorithm}[t]
\caption{\textsc{Emit}: emit a vertex, ring markers, and ordered subtrees}
\label{alg:pub-fddfs-emit}
\small
\begin{algorithmic}[1]
\Require Current vertex $v$; shared state from Algorithm~\ref{alg:pub-fddfs-second}
\Ensure Append the subtree rooted at $v$ to $S$ and update $\eta$
\Procedure{Emit}{$v$}
  \State $S\gets S\Vert\langle\mathrm{Atom}[x(v)]\rangle$
  \For{$e\in O_v$ in list order}
    \State $j\gets\min\bigl(\mathbb N_{>0}\setminus\operatorname{range}(\eta)\bigr)$ \Comment{Smallest free index}
    \State $\eta[e]\gets j$; \Call{EmitBond}{$z(e)$}
    \State $S\gets S\Vert\langle R_j\rangle$
  \EndFor
  \For{$e\in C_v$ in list order}
    \State $j\gets\eta[e]$; $S\gets S\Vert\langle R_j\rangle$; \textbf{delete} $\eta[e]$
  \EndFor
  \State $d\gets|\chi_v|$
  \For{$i=1,\ldots,d$}
    \State $u\gets\chi_v[i]$
    \If{$i<d$}
      \State $S\gets S\Vert\langle\mathtt{(}\rangle$
    \EndIf
    \State \Call{EmitBond}{$z(\{v,u\})$}; \Call{Emit}{$u$}
    \If{$i<d$}
      \State $S\gets S\Vert\langle\mathtt{)}\rangle$
    \EndIf
  \EndFor
\EndProcedure
\Statex
\Procedure{EmitBond}{$z$}
  \If{$z\ne z_0$}
    \State $S\gets S\Vert\langle\mathrm{Bond}[z]\rangle$
  \EndIf
\EndProcedure
\end{algorithmic}
\end{algorithm}

Since all openings precede closings at a vertex, an index closed at that vertex can be reused only at a later vertex. Traversing children in $\chi_v$ order preserves the discovery order $\tau$, so each non-tree edge opens before it closes.

\paragraph{Example.}
Consider a tree path $A-B-C$ with a branch $D$ at $B$ and a non-tree edge $A-C$. With default attributes on all edges, one encoding is
\[
\mathrm{Atom}[x_A]\ R_1\ \mathrm{Atom}[x_B]\ (\mathrm{Atom}[x_D])\ \mathrm{Atom}[x_C]\ R_1.
\]
The first $R_1$ records $A$, and the second restores edge $A-C$ at $C$. Parentheses attach $D$ to $B$. A nondefault attribute on $A-C$ is emitted immediately before its opening marker.

\subsection{Decoding and reversibility}

The decoder maintains the current vertex, a branch stack, and an active ring table. A node symbol creates a vertex and connects it to the current vertex using the pending edge attribute, defaulting to $z_0$. Parentheses save and restore the current vertex. A ring marker first stores an endpoint and edge attribute, then closes that edge on its next occurrence and deletes the stored entry. A component separator clears the current parent.

Algorithm~\ref{alg:pub-fddfs-decode} gives the inverse for a complete valid encoding. \textsc{NewVertex} creates an attributed vertex and returns its index; \textsc{AddEdge} adds an attributed undirected edge. Variable $p$ stores the pending edge attribute, $B$ is the branch stack, and $H$ stores open ring endpoints.

\begin{algorithm}[t]
\caption{\textsc{Decode}: reconstruct an attributed graph from FDDFS}
\label{alg:pub-fddfs-decode}
\small
\begin{algorithmic}[1]
\Require Complete valid sequence $S_G$; default edge attribute $z_0$
\Ensure Reconstructed graph $G'\cong G$
\Function{Decode}{$S_G,z_0$}
  \State $G'\gets(\varnothing,\varnothing,\varnothing,\varnothing)$; $v\gets\bot$; $p\gets z_0$
  \State $B\gets\langle\rangle$; $H\gets\varnothing$
  \For{$t\in S_G$ from left to right}
    \If{$t=\mathrm{Atom}[x]$}
      \State $u\gets$ \Call{NewVertex}{$G',x$}
      \If{$v\ne\bot$}
        \State \Call{AddEdge}{$G',v,u,p$}
      \EndIf
      \State $v\gets u$; $p\gets z_0$
    \ElsIf{$t=\mathrm{Bond}[z]$}
      \State $p\gets z$
    \ElsIf{$t=\mathtt{(}$}
      \State \Call{Push}{$B,v$}
    \ElsIf{$t=\mathtt{)}$}
      \State $v\gets$ \Call{Pop}{$B$}
    \ElsIf{$t=R_j$}
      \If{$j\notin\operatorname{dom}(H)$}
        \State $H[j]\gets(v,p)$
      \Else
        \State $(u,z)\gets H[j]$; \Call{AddEdge}{$G',u,v,z$}
        \State \textbf{delete} $H[j]$
      \EndIf
      \State $p\gets z_0$
    \ElsIf{$t=\mathrm{SEP}$}
      \State $v\gets\bot$; $p\gets z_0$
    \EndIf
  \EndFor
  \State \Return $G'$
\EndFunction
\end{algorithmic}
\end{algorithm}

\begin{appendixproposition}[Strict reversibility of FDDFS]
Fix the symbol interpretation, default edge attribute, and traversal rules. For any finite simple undirected graph $G$ whose attributes and active ring indices lie within the supported vocabulary, the complete encoding satisfies
\begin{equation}
\operatorname{Dec}(\operatorname{Enc}(G))\cong G.
\label{eq:pub-reversibility}
\end{equation}
The isomorphism preserves node attributes, edge attributes, and adjacency.
\end{appendixproposition}
\begin{proof}
The spanning forest visits every vertex once, and the second traversal emits its complete attribute once. This induces a bijection between original vertices and decoded vertices created in emission order. Each tree edge is recovered from a parent--child relation, with its attribute uniquely given by an explicit symbol or the fixed default. The branch stack restores the correct parent for every subtree. Each non-tree edge opens at one endpoint and closes at the other; its index is not reused while active, uniquely recovering its endpoints and attribute. Component delimiters preserve components without adding cross-component edges. Under the induced vertex bijection, all attributes and edges are therefore identical.
\end{proof}

Tie-breaking uses input vertex indices, so isomorphic graphs may produce different, equally decodable sequences. The guarantee is reconstruction up to attributed-graph isomorphism, not a unique canonical string. Syntactically invalid generated sequences are rejected.

\paragraph{Length and complexity.}
For $n$ vertices, $m$ undirected edges, $c$ components, $b_{\rm br}$ parenthesized branches, and $m_{\rm nd}$ nondefault edges,
\begin{equation}
|S_G|=n+2(m-n+c)+2b_{\rm br}+m_{\rm nd}+(c-1).
\end{equation}
The terms count node symbols, ring markers, parentheses, nondefault edge symbols, and component delimiters. With fixed frequency lookups, adjacency sorting costs $O(\sum_v\deg(v)\log\deg(v))$. Including component and ring-event ordering, the overall time complexity is
\begin{equation}
O((n+m)\log(n+m)).
\end{equation}
The two traversals and decoding scan are linear, and storage is $O(n+m)$. The frozen vocabulary supports 249 reusable ring indices. Inputs outside the supported attributes or ring capacity are not encoded. Reversibility applies to complete sequences, not arbitrary truncated prefixes.

\FloatBarrier
\section{Tokenization and Representation Analysis}
\label{app:tokenization}

BPE merges adjacent FDDFS symbols into variable-length tokens. All molecular domains share one vocabulary and one ordered set of merge rules. Merging changes sequence segmentation but not the expanded base-symbol sequence.

\subsection{Vocabulary and merge rules}

We use the notation of Algorithm~\ref{alg:MolToken-tokenization}: $\mathcal W$ is the vocabulary and $\mathcal R$ is the ordered merge list. The initial alphabet contains atom attributes, nondefault bond attributes, and branch, ring, and component-boundary symbols. Each iteration counts adjacent symbol pairs, selects a most frequent pair $(a,b)$, introduces a new symbol $c$ with rule $(a,b)\mapsto c$, and replaces nonoverlapping occurrences from left to right. Ties are broken lexicographically by integer symbol pairs. Neither counting nor replacement crosses a molecular sample boundary.

Learning first applies a 70-merge prefix selected by the subset-stability experiment in Appendix~\ref{app:bpe-prefix}, then continues on the complete five-domain corpus. The final codebook is truncated by a pair-frequency threshold of 80,000, retaining 16,621 merges. The last retained count is 80,001, and the next recorded candidate has count 79,993. Table~\ref{tab:pub-vocabulary} gives the frozen vocabulary. These frequencies count pairs when selected during learning, not token usage after final segmentation.

\begin{table}[!htbp]\centering\small
\caption{FDDFS/BPE vocabulary. Model-special symbols are distinct from graph-grammar symbols.}\label{tab:pub-vocabulary}
\begin{tabular}{lr}\toprule
Symbol category & Count\\\midrule
Atom-attribute tuples & 326\\
Nondefault edge-attribute tuples & 5\\
Reusable ring markers & 249\\
Branch parentheses and component delimiter & 3\\
BPE merge symbols & 16,621\\\midrule
Content vocabulary & 17,204\\
Model-special symbols: PAD, BOS, EOS & 3\\
Total model vocabulary & 17,207\\\bottomrule
\end{tabular}
\end{table}

The five nondefault edge attributes are $(2,0,0)$, $(2,0,2)$, $(2,0,3)$, $(3,0,0)$, and $(4,1,0)$, covering double bonds with different stereochemical tags, triple bonds, and aromatic bonds. Ordinary single bonds use the omitted default attribute. Thus, the number of edge-attribute symbols is not the number of chemical bond orders.

Each learned symbol stores its two constituents. Recursively expanding the ordered rules recovers the FDDFS sequence; for a complete tokenized graph $t$,
\begin{equation}
\operatorname{Dec}\bigl(\operatorname{Expand}_{\mathcal R}(t)\bigr)\cong G.
\end{equation}
BPE expansion followed by FDDFS decoding therefore preserves attributed-graph reconstruction.

\subsection{Merge-prefix stability and memory requirements}
\label{app:bpe-prefix}

\paragraph{Motivation.}
The complete FDDFS corpus contains 710,777,441,079 base tokens. Incremental BPE maintains sequences as doubly linked lists and stores occurrence locations, counts, and candidates for adjacent pairs. A merge updates only affected adjacencies rather than rescanning the corpus. Memory depends on token and occurrence-index counts, not only vocabulary size. In the implementation, linked-list nodes occupy 8 or 16 bytes and occurrence entries occupy 6 or 8 bytes, in addition to hash tables, dynamic-array capacity, and priority queues. Building these structures directly over the uncompressed corpus is therefore memory-intensive.

We first learn a stable high-frequency prefix on a subset, then stream through the full corpus and apply it to individual sequences. This step does not build a corpus-wide occurrence index. The subsequent learner constructs fresh indices and recomputes full-corpus frequencies on the shortened sequences. The prefix changes the initial segmentation for this stage without dropping samples or merging across their boundaries.

\paragraph{Quantitative choice of prefix length.}
FDDFS token files are shuffled with seed 20260620 to construct nested subsets at approximately 0.1\%, 1\%, and 10\% of the token budget. Each subset undergoes 100 merges with minimum frequency 1, using the same integer IDs and tie-breaking rule. Table~\ref{tab:pub-prefix-probe} reports subset sizes and recorded memory. Process counts differ across subsets; the reported peak is for the coordinating process (rank 0), not the sum across processes.

\begin{table}[!htbp]\centering\small
\caption{Merge-prefix experiments. Token counts are in billions; memory is the recorded rank-0 peak.}
\label{tab:pub-prefix-probe}
\begin{tabular}{lrrrr}\toprule
Target fraction & Tokens (B) & Records & Processes & Peak memory (GB)\\\midrule
0.1\% & 0.715 & 342,972 & 2 & 14.4\\
1\% & 7.109 & 3,213,065 & 4 & 58.9\\
10\% & 71.081 & 32,401,715 & 8 & 261.7\\\bottomrule
\end{tabular}
\end{table}

Agreement is assessed by comparing the ordered pair $(a,b)$ selected at each iteration, not by requiring raw counts to match across subset sizes. The 1\% and 10\% subsets agree for 71 consecutive merges and first diverge at merge 72. The 0.1\% subset agrees with each larger subset for only 21 merges. We select the first 70 rules from the 10\% subset, within the common prefix of the two larger subsets. Table~\ref{tab:pub-prefix-agreement} uses one-based iteration numbers.

\begin{table}[!htbp]\centering\small
\caption{Agreement in ordered merge choices across subset sizes.}
\label{tab:pub-prefix-agreement}
\begin{tabular}{lrr}\toprule
Subset pair & Common prefix & First differing merge\\\midrule
0.1\% vs.\ 1\% & 21 & 22\\
0.1\% vs.\ 10\% & 21 & 22\\
1\% vs.\ 10\% & 71 & 72\\\bottomrule
\end{tabular}
\end{table}

This verifies iteration-wise consistency of the selected prefix between the 1\% and 10\% scales and provides empirical support for reuse. It does not guarantee invariant merge order at arbitrary corpus scales. After applying the fixed prefix, each subsequent iteration aggregates integer pair counts over the complete shortened corpus and performs the globally selected nonoverlapping replacement.

\paragraph{Full-corpus precompression.}
All 323,402,911 records are retained. Applying the 70 rules reduces the token count from 710,777,441,079 to 64,883,465,080, a $10.95\times$ shortening or approximately 90.87\% reduction. This measures the sequence volume entering index construction, not a measured proportional reduction in peak memory. The final codebook retains another 16,551 merges, for 16,621 in total, and the final content sequences contain 9,902,656,060 tokens. The remaining vocabulary is learned from the complete corpus, not solely from a subset.

\subsection{Compression and length-statistic conventions}
\label{app:compression}

Domain-wise compression and length distributions are reported in the main-text Table~\ref{tab:domain-tokenization}. They use the same complete graph corpus, containing 332,121,946,865 heavy atoms and 365,256,017,512 undirected bonds. Without EOS, PAD, or training-length truncation, compression is
\begin{equation}
\rho=\frac{\sum_i |S_i|}{\sum_i|t_i|}.
\label{eq:pub-compression}
\end{equation}
Domain statistics restrict these sums to the corresponding records; they do not average per-sample or per-domain ratios. Appending EOS to each BPE sequence changes the corpus-wide ratio from 71.78 to 69.51. Length quantiles use linear interpolation at position $(n-1)q$ for $n$ records and quantile level $q$. Counts are displayed in millions or billions, while ratios are computed from unrounded integer totals.

\subsection{Structural fragments and cross-domain vocabulary}
\label{app:bpe-examples}

Figure~\ref{fig:bpe-merge} traces two paths in the frozen codebook. An aromatic C--N fragment merges into an imidazole motif and then a histidine-related fragment. Another branch forms an adenine-related local motif and combines it with sugar--phosphate fragments. A single arrow represents one merge; paired arrows omit intermediate nodes spanning two merges. Gray attachment points indicate fragment boundaries in the reference molecule and are not part of the token.

Token boundaries need not coincide with complete biological building blocks. The illustrated imidazole fragment covers the five-membered ring in the reference histidine, whereas the histidine-related fragment covers 10 of its 11 heavy atoms. The DNA fragment covers parts of two adjacent nucleotides in the reference sequence CA, containing 3 and 16 atoms from the respective units. The adenine-related motif is also partial rather than the complete fused-ring system. Fragment names describe molecular context, not additional functional annotations.

\subsection{Two-dimensional visualization of token composition}

\begin{figure}[t]\centering
\includegraphics[width=\linewidth,height=0.52\textheight,keepaspectratio]{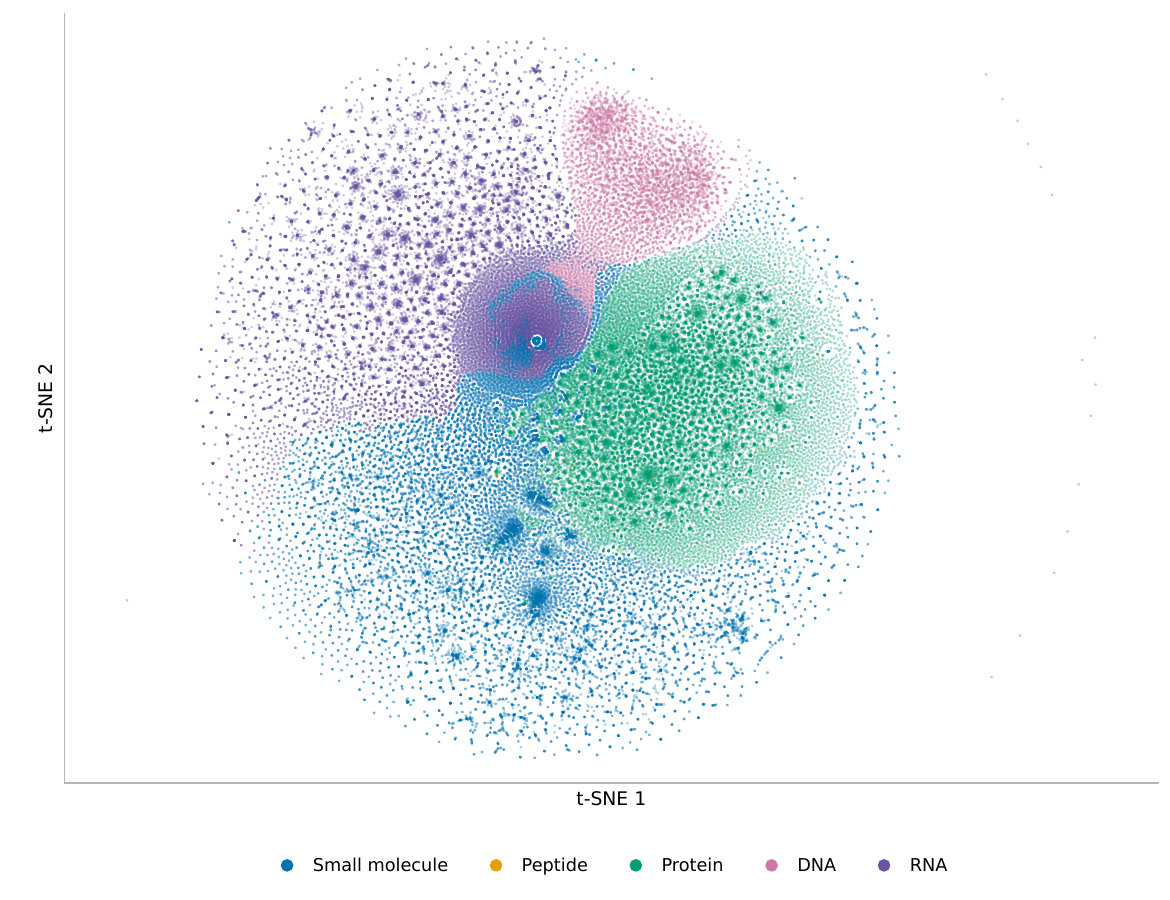}
\caption{Token-frequency visualization across five domains. Each point is one sequence, sampled in proportion to domain record counts. The small peptide population reflects its lower record share.}
\label{fig:pub-tsne}
\end{figure}

We sample 100,000 training sequences without replacement in proportion to domain record counts: 28,587 small molecules, 261 peptides, 33,499 proteins, 7,286 DNA sequences, and 30,367 RNA sequences. Each full content sequence is represented by a normalized 17,204-dimensional token-frequency vector, without EOS or TF--IDF weighting.

t-SNE uses Euclidean distance, perplexity 30, seed 42, and 1,500 iterations. PCA initializes the embedding but does not reduce the input feature dimension. Domain labels are used only for coloring. Figure~\ref{fig:pub-tsne} shows local patterns in token composition under the shared vocabulary. 

\FloatBarrier

\section{Scaling Estimation and Joint-Pretraining Results}
\label{app:scaling}
\label{app:scaling_analysis}

\begin{table}[t]
    \centering
    \caption{Fitted parameters of the scaling relations in ~\eqref{eq:scaling-relations}.}
    \label{tab:scaling-all-settings}
    \begingroup
    \small
    \setlength{\tabcolsep}{4pt}
    \renewcommand{\arraystretch}{1.10}
    \begin{tabular*}{\linewidth}{@{\extracolsep{\fill}}lrrrrrr@{}}
        \toprule
        Domain
            & \multicolumn{2}{c}{Model scale}
            & \multicolumn{2}{c}{Data scale}
            & \multicolumn{2}{c}{Loss} \\
        \cmidrule(lr){2-3}
        \cmidrule(lr){4-5}
        \cmidrule(lr){6-7}
            & $a_s$ & $\log_{10}K_{N,s}$
            & $b_s$ & $\log_{10}K_{D,s}$
            & $u_s$ & $v_s$ \\
        \midrule
        \multicolumn{7}{@{}l}{\textit{Multi-to-multi} ($s=\texttt{m-to-m}$)} \\
        Mixture
            & $0.5430$ & $-2.1959$
            & $0.4570$ & $1.4177$
            & $-0.1988$ & $8.0359$ \\
        \midrule
        \multicolumn{7}{@{}l}{\textit{Single-to-single} ($s=\texttt{1-to-1}$)} \\
        Small molecule
            & $0.7526$ & $-5.4861$
            & $0.2474$ & $4.7079$
            & $-0.4683$ & $10.4670$ \\
        Peptide
            & $0.8265$ & $-5.9857$
            & $0.1735$ & $5.2076$
            & $-1.4068$ & $26.8708$ \\
        Protein
            & $0.4435$ & $-0.5771$
            & $0.5565$ & $-0.2011$
            & $-0.0899$ & $6.1970$ \\
        DNA
            & $0.3970$ & $0.3386$
            & $0.6030$ & $-1.1168$
            & $-0.1306$ & $7.8273$ \\
        RNA
            & $0.6385$ & $-3.6437$
            & $0.3615$ & $2.8655$
            & $-0.4260$ & $11.4839$ \\
        \midrule
        \multicolumn{7}{@{}l}{\textit{Multi-to-single} ($s=\texttt{m-to-1}$)} \\
        Small molecule
            & $0.5650$ & $-2.5077$
            & $0.4350$ & $1.7295$
            & $-0.4421$ & $10.5098$ \\
        Peptide
            & $0.4475$ & $-0.5698$
            & $0.5525$ & $-0.2083$
            & $-0.0780$ & $6.1937$ \\
        Protein
            & $0.4982$ & $-1.4985$
            & $0.5018$ & $0.7204$
            & $-0.0755$ & $5.9996$ \\
        DNA
            & $0.5714$ & $-2.8415$
            & $0.4286$ & $2.0634$
            & $-0.1123$ & $7.6592$ \\
        RNA
            & $0.5328$ & $-1.9627$
            & $0.4672$ & $1.1846$
            & $-0.4508$ & $12.2026$ \\
        \bottomrule
    \end{tabular*}
    \par\vspace{2pt}
    {\footnotesize\raggedright
    $C$ is measured in FLOPs, $N$ in parameters, and $D$ in training input tokens.
    For $\texttt{m-to-1}$, $C$ and $D$ refer to the full training mixture.
    No scaling relation is fitted for $\texttt{1-to-m}$.
    \par}
    \endgroup
\end{table}

For each training--evaluation setting $s$, we first estimate the optimal model size at fixed compute and then fit $N_s^*(C)$, $D_s^*(C)$, and $L_s^*(C)$ across budgets. Figure~\ref{fig:aggregate_scaling} presents the joint-pretraining curves and extrapolation results. As in the main text, we use \emph{loss} to denote autoregressive negative log-likelihood.

\subsection{Loss Definition and Estimation}
\label{app:loss_estimation}

\paragraph{Loss objective.}
All scaling experiments use autoregressive negative log-likelihood, reported in nats/token; ~\eqref{eq:ar-objective} defines the loss and supervised positions. Many-to-many and many-to-one use terminal training loss; one-to-one and one-to-many use test loss measured on fixed test sets with the budget-end model.

\paragraph{Test splits and mixture weighting.}
 Downstream SFT splits used for early stopping and checkpoint selection remain validation sets. Joint pretraining uses the periodic holdout in Appendix~\ref{app:datasets}; single-domain and one-to-many experiments use the fixed domain splits in Appendix~\ref{app:full_mixture}. Scaling runs use budget-end models. The single-domain model-size grids were supplemented using completed runs' test losses to cover both sides of the minima.

For one-to-many evaluation, we pool the five domains' NLL sums and prediction-token counts for each model:
\begin{equation}
L_{\mathrm{all,test}}(\theta)=
\frac{\sum_k T_k L_{k,\mathrm{test}}(\theta)}{\sum_k T_k}.
\label{eq:pub-test-mixture}
\end{equation}
All evaluated models share this test mixture and denominator; Table~\ref{tab:pub-validation} lists $T_k$.

\paragraph{Online estimation and data repetition.}
Chinchilla uses smoothed training loss as an unbiased estimate of test loss in the infinite-data regime \citep{hoffmann2022empirical}. We use terminal training loss to analyze joint-training loss frontiers and report the available training--test pairs below. For data repetition, \emph{Scaling Data-Constrained Language Models} observes that up to four passes over repeated data can achieve similar test loss to training on more unique data at fixed compute \citep{muennighoff2025scaling}. We define $D$ as cumulative input-token presentations.

\paragraph{Paired training and test measurements.}
Training logs and complete in-domain test loss are available for 146 single-domain runs. This comparison estimates training loss from logs covering the final 10\% of optimizer steps, weighted by effective prediction tokens.

For run $i$, define $\Delta_i=L_{i,\mathrm{test}}-\widehat L_{i,\mathrm{on}}$. With equal weight per run, we report
\begin{equation}
\overline\Delta=\frac{1}{n}\sum_i\Delta_i,\qquad
\operatorname{MAE}_{\Delta}=\frac{1}{n}\sum_i|\Delta_i|.
\end{equation}
Across the 146 pairs, the signed mean is $-0.000795$ nats/token and the mean absolute difference is $0.003004$ nats/token. Table~\ref{tab:pub-loss-pairs} lists domain-level results, paired-run coverage, and training-pass ranges.
\begin{table}[!htbp]\centering\small
\setlength{\tabcolsep}{5pt}
\caption{Existing single-domain online--test pairs. Differences are test minus online, in nats/token, with equal weight per run. Pass ranges cover only paired runs and use cumulative input tokens divided by domain training-input volume.}\label{tab:pub-loss-pairs}
\begin{tabular}{lrrrr}\toprule
Training domain & Paired/all runs & Signed mean & Mean absolute & Pass range\\\midrule
Small molecule & 32/49 & $+0.000542$ & 0.003134 & 0.51--2.74\\
Peptide & 41/41 & $-0.003172$ & 0.005027 & 0.14--9.71\\
Protein & 27/45 & $-0.000023$ & 0.000373 & 0.41--1.92\\
DNA & 14/41 & $+0.001161$ & 0.001412 & 0.72--3.85\\
RNA & 32/51 & $-0.000592$ & 0.003198 & 0.43--1.93\\\midrule
Total & 146/227 & $-0.000795$ & 0.003004 & 0.14--9.71\\\bottomrule
\end{tabular}
\end{table}

\subsection{Experimental budgets and within-budget optima}
\label{app:vertex-estimation}

Joint pretraining uses the final analysis set underlying the main-text figures, the architectures in Table~\ref{tab:architectures}, and ten budgets:
\begin{equation}
C\in\{0.35,0.5,0.7,1.0,1.3,1.6,2.0,2.4,2.9,3.5\}\times10^{18}\ \mathrm{FLOPs}.
\end{equation}
Within budget $C_j$, let $q_i=\log_{10}N_i$ and $y_i$ be the corresponding terminal loss. Observations satisfying $y_i-\min_ry_r\leq0.05$ are retained; if fewer than three remain, all observations at that budget are used. Least squares fits
\begin{equation}
\widehat L_j(q)=\gamma_{0,j}+\gamma_{1,j}q+\gamma_{2,j}q^2.
\end{equation}
For $\gamma_{2,j}>0$, the vertex gives
\begin{equation}
\begin{split}
q_j^*&=-\frac{\gamma_{1,j}}{2\gamma_{2,j}},\qquad N_j^*=10^{q_j^*},\\
D_j^*&=\frac{C_j}{6N_j^*},\qquad L_j^*=\widehat L_j(q_j^*).
\end{split}
\label{eq:pub-vertex}
\end{equation}
These are continuous fitted optima, not additional trained models. The quadratic is a local estimator, not an assumed global loss surface at arbitrary model and data scales.

\begin{table}[!htbp]\centering\small
\caption{IsoFLOP vertices underlying the main joint-pretraining curves.}\label{tab:pub-joint-vertices}
\begin{tabular}{rrrr}\toprule
$C$ ($10^{18}$ FLOPs) & $N^*$ (M) & $D^*$ (B) & $L^*$\\\midrule
0.35 & 20.905 & 2.790 & 4.557310\\
0.50 & 24.670 & 3.378 & 4.519640\\
0.70 & 33.676 & 3.464 & 4.485439\\
1.00 & 37.447 & 4.451 & 4.452312\\
1.30 & 45.924 & 4.718 & 4.428747\\
1.60 & 50.475 & 5.283 & 4.412010\\
2.00 & 55.694 & 5.985 & 4.395639\\
2.40 & 60.810 & 6.578 & 4.383515\\
2.90 & 62.053 & 7.789 & 4.370839\\
3.50 & 76.364 & 7.639 & 4.357202\\\bottomrule
\end{tabular}
\end{table}
Figure~\ref{fig:aggregate_scaling}(a) shows the curves; Table~\ref{tab:pub-joint-vertices} lists their vertices.

\subsection{Across-budget fits}

Ordinary least squares on the vertices estimates
\begin{equation}
\log_{10}N_s^*(C)=a_s\log_{10}C+c_{N,s}.
\end{equation}
The compute constraint gives
\begin{equation}
b_s=1-a_s,\qquad c_{D,s}=-\log_{10}6-c_{N,s}.
\end{equation}
Thus $a_s+b_s=1$ and the data exponent is not independently estimated. Optimal loss follows the empirical semi-log relation $L_s^*(C)=u_s\log_{10}C+v_s$; $u_s$ is a slope against log compute, not a power-law exponent of $\log L$.

The joint-pretraining fits used in the main text are
\begin{align}
\log_{10}N^*(C)&=0.5430459\log_{10}C-2.1958587,\\
\log_{10}D^*(C)&=0.4569541\log_{10}C+1.4177074,\\
L^*(C)&=-0.1987741\log_{10}C+8.0359430.
\label{eq:pub-joint-fits}
\end{align}
The corresponding coefficients of determination are 0.987126, 0.981915, and 0.992998. Substitute FLOPs for $C$, parameter count for $N$, and input-token count for $D$. Embeddings are included in $N$, with tied weights counted once.

\subsection{Empirical loss-variation scale}

Five groups of repeated configurations provide an empirical scale of loss variation. For the selected paired repeats,
\begin{equation}
\widehat\sigma=\frac{\operatorname{mean}|\Delta L|}{\sqrt{2}}=0.00202.
\end{equation}
The out-of-sample checks below express prediction errors relative to this scale. It is not the standard deviation of online--test differences.

\subsection{Out-of-sample prediction}
\label{app:scaling_validation}




\paragraph{High-compute loss.}
The 0.55B model consumes $1.3117365\times10^{20}$ FLOPs, approximately 37.48 times the largest fitting budget. Predicted online loss is 4.037036 and observed loss is 4.034795, a difference of $-0.00224161$, or approximately $1.11\widehat\sigma$ (Figure~\ref{fig:aggregate_scaling}(c)). Its size is selected from the fitted relation, and training presents approximately 3.87 passes of input tokens. This tests extrapolation of terminal online loss at the selected configuration.
\FloatBarrier
\section{Domain-Wise Scaling and Cross-Domain Comparisons}
\label{app:category-validation}

Figure~\ref{fig:cross_domain_frontiers} compares single-domain and joint-training loss frontiers and model--data configurations. This section provides complete within-budget curves, allocation coefficients, and test settings. Loss sources and their scope are specified in Appendix~\ref{app:loss_estimation}.

\subsection{Complete single-domain results}
\label{app:domain_scaling}

Single-domain pretraining comprises 227 runs and 27 fixed-budget curves. Each observation evaluates the complete in-domain test set. Unlike the local loss filtering used in many-to-many analysis, each single-domain quadratic uses all observations at its budget. A supported vertex requires at least five observations, $R^2\geq0.8$, at least two distinct parameter sizes on each side of both the observed minimum and fitted vertex, and at most one grid-position difference between the fitted and observed minima.

\begin{table}[!htbp]\centering\small
\caption{Single-domain experimental coverage and vertex support.}\label{tab:pub-single-support}
\begin{tabular}{lrrr}\toprule
Domain & Runs & Budgets & Supported vertices\\\midrule
Small molecule & 49 & 6 & 6\\
Peptide & 41 & 3 & 2\\
Protein & 45 & 6 & 5\\
DNA & 41 & 6 & 4\\
RNA & 51 & 6 & 5\\\midrule
Total & 227 & 27 & 22\\\bottomrule
\end{tabular}
\end{table}

\begin{figure}[t]\centering
\includegraphics[width=\linewidth,height=0.79\textheight,keepaspectratio]{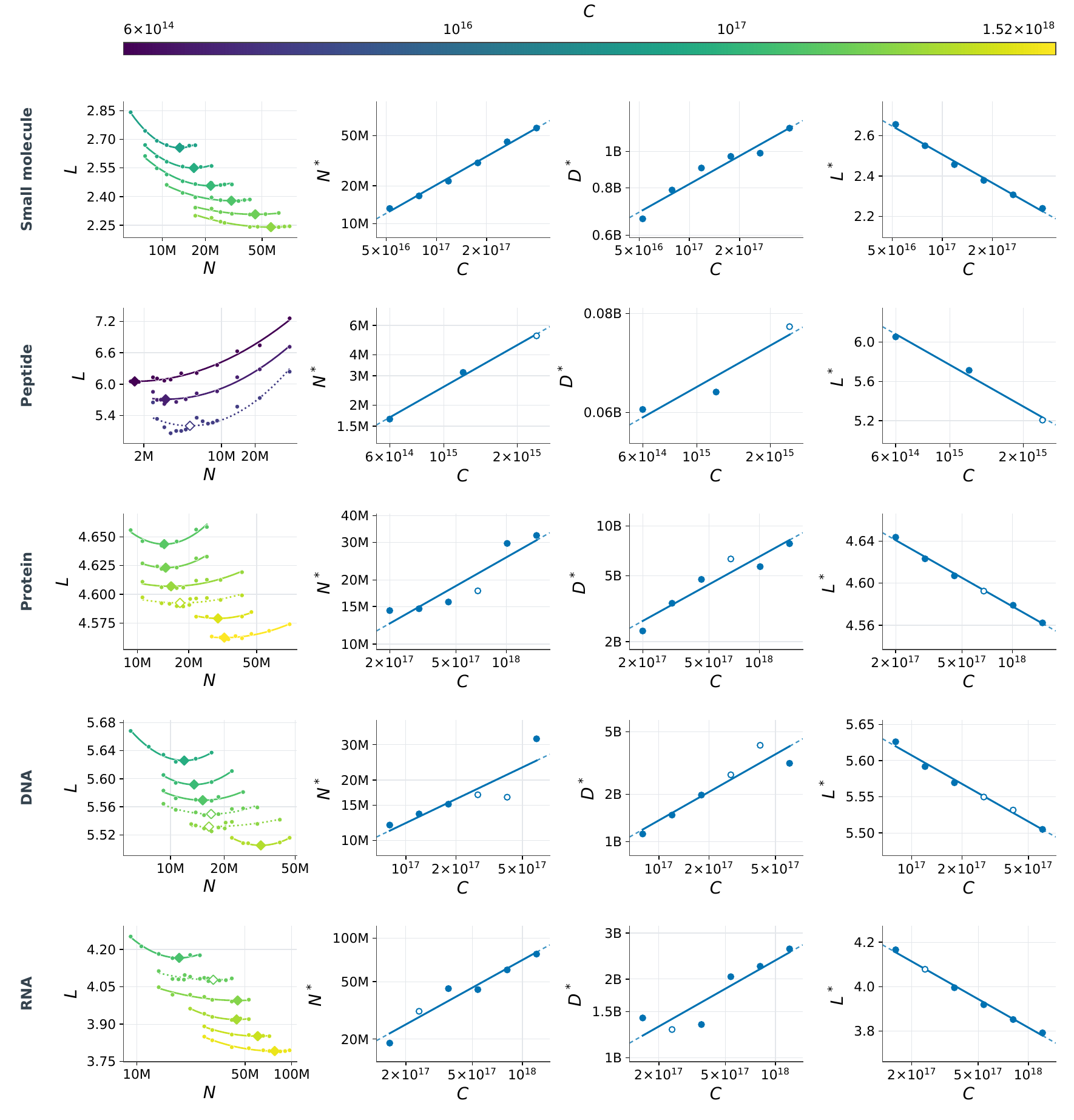}
\caption{Single-domain IsoFLOP curves and budget optima. Rows: small molecule, peptide, protein, DNA, RNA. Columns: within-budget curves, optimal model size, optimal training tokens, optimal loss. Solid lines denote fits, dashed lines extrapolation, and open vertices weak support.}
\label{fig:pub-single}
\end{figure}

The five weakly supported vertices occur at protein budget 4, DNA budgets 4 and 5, RNA budget 2, and peptide budget 3. The first four fail the $R^2$ threshold; the peptide curve has a discrepancy between fitted and observed minimum locations. Table~\ref{tab:pub-single-fits} uses all 27 budget vertices. Figure~\ref{fig:pub-single} shows the complete curves, with open markers for weakly supported vertices.

\begin{table}[!htbp]\centering\small
\caption{One-to-one scaling coefficients. The allocation exponents are $a_s,b_s$; $u_s$ is the loss slope against $\log_{10}C$.}\label{tab:pub-single-fits}
\begin{tabular}{lrrrrrr}\toprule
Domain & $a_s$ & $b_s$ & $R_N^2$ & $R_D^2$ & $u_s$ & $R_L^2$\\\midrule
Small molecule & 0.7526 & 0.2474 & 0.9938 & 0.9457 & -0.4683 & 0.9920\\
Peptide & 0.8265 & 0.1735 & 0.9951 & 0.8994 & -1.4068 & 0.9874\\
Protein & 0.4435 & 0.5565 & 0.8563 & 0.9036 & -0.0899 & 0.9956\\
DNA & 0.3970 & 0.6030 & 0.7640 & 0.8820 & -0.1306 & 0.9893\\
RNA & 0.6385 & 0.3615 & 0.9371 & 0.8268 & -0.4260 & 0.9949\\\bottomrule
\end{tabular}
\end{table}

The domain exponents $a_s$ range from 0.3970 to 0.8265. Peptide experiments cover only three budgets, and the cap for some supplementary configurations is relaxed to ten data passes. Their exponent should therefore be interpreted alongside the narrower budget range and data repetition. These experiments have no independent training replicates; $R^2$ describes fit quality only.

\subsection{Domain-specific optima under joint pretraining}

For each jointly pretrained model, we extract five domain-specific online loss estimates and locate optima at the same total compute budget. Here $D_k^*(C)=C/(6N_k^*(C))$ is the total mixed-domain training volume of the model selected for domain $k$'s objective, not the training volume of domain $k$ alone. Different domains can select different models at a given budget; these vertices are not five simultaneous optima of one model.

Across-budget allocation fits retain curves that are convex, have a vertex within the observed parameter range, and have an observed minimum away from the grid boundary. 
\begin{table}[!htbp]\centering\small
\caption{Domain-specific scaling coefficients under joint pretraining. }\label{tab:multi-fits}
\begin{tabular}{lrrrrrr}\toprule
Domain & Vertices & $a_s$ & $b_s$ & $u_s$ & $R_N^2$ & $R_L^2$\\\midrule
Small molecule & 10 & 0.564974 & 0.435026 & -0.442127 & 0.991557 & 0.994598\\
Peptide & 4 & 0.447480 & 0.552520 & -0.078048 & 0.988031 & 0.995911\\
Protein & 8 & 0.498211 & 0.501789 & -0.075485 & 0.954691 & 0.997835\\
DNA & 10 & 0.571420 & 0.428580 & -0.112323 & 0.953617 & 0.994661\\
RNA & 10 & 0.532794 & 0.467206 & -0.450838 & 0.988513 & 0.988771\\
\bottomrule\end{tabular}\end{table}

\begin{figure}[t]\centering
\includegraphics[width=\linewidth,height=0.79\textheight,keepaspectratio]{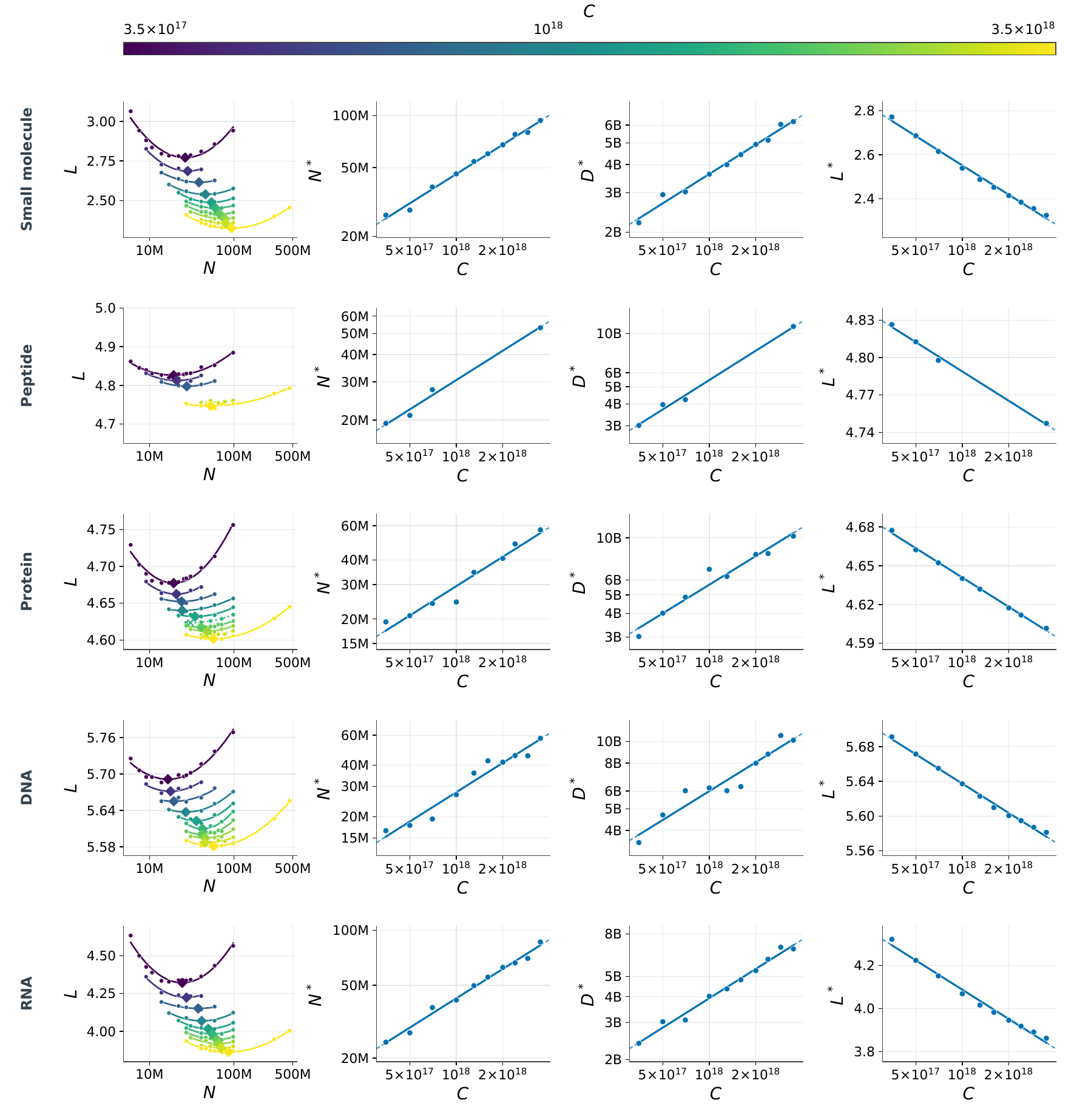}
\caption{Joint-pretraining IsoFLOP curves and domain-specific optima, with the same layout as Figure~\ref{fig:pub-single}. Here $C$ and $D^*$ count total mixed-domain compute and training tokens. }
\label{fig:pub-multi}
\end{figure}

Figure~\ref{fig:pub-multi} shows the corresponding curves. Excluding the peptide subset, model-size exponents range from 0.4982 to 0.5714, a narrower range than in single-domain training.

\subsection{Loss frontiers and target-domain data efficiency}
\label{app:cross_domain_comparison}

\paragraph{Resource accounting.}
The two joint-training frontiers in Figure~\ref{fig:cross_domain_frontiers} use the same configurations, expressed with total resources or target-domain shares under ~\eqref{eq:pub-accounting}. In the $N$--$D$ panel, they have identical $N$ coordinates and their vertical coordinates differ by $r_k$. In the loss--compute panel, losses are identical and compute coordinates are multiplied by $r_k$.

\paragraph{Coverage.}
Across the ten joint budgets, small molecules, peptides, proteins, DNA, and RNA have 10, 4, 8, 10, and 10 interior quadratic vertices, respectively. Other budgets are represented by observed grid minima, without treating a boundary minimum as an established continuous optimum. 

 Its orange and green markers are the same configuration under two accounting scales.


These frontiers correspond to their respective optimal model configurations. Single-domain training uses test loss and joint training uses training loss, as described in Appendix~\ref{app:loss_estimation}. Target-domain resource axes use $r_kC$ and $r_kD$; the joint run's total compute budget remains $C$.

\subsection{Joint evaluation after single-domain pretraining}
\label{app:full_mixture}

Figure~\ref{fig:single_to_all} evaluates a fixed five-domain test set using prediction-token weighting:
\begin{equation}
L_{\rm all}(\theta)=\frac{\sum_k T_kL_k(\theta)}{\sum_kT_k}.
\label{eq:pub-full-mixture}
\end{equation}
Table~\ref{tab:pub-validation} specifies record counts and denominators. 

\begin{table}[!htbp]\centering\small
\caption{Fixed joint test set and evaluated models by training domain. All models use the same complete test objective.}\label{tab:pub-validation}
\begin{tabular}{lrrr}\toprule
Domain & Test records & Prediction tokens & Evaluated models\\\midrule
Small molecule & 462,035 & 4,614,732 & 32\\
Peptide & 4,167 & 81,620 & 35\\
Protein & 540,806 & 27,093,028 & 24\\
DNA & 117,276 & 6,625,302 & 14\\
RNA & 491,528 & 11,022,322 & 31\\\midrule
Total & 1,615,812 & 49,437,004 & 136\\\bottomrule
\end{tabular}
\end{table}

The evaluation covers 136 of the 227 single-domain models.  Lines connect measured observations only.

\begin{table}[!htbp]\centering\small
\caption{Increasing RNA training compute at fixed model size, 41,034,752 parameters.}\label{tab:pub-rna-example}
\begin{tabular}{rrr}\toprule
$C$ (FLOPs) & In-domain test loss & Joint test loss\\\midrule
$2.4\times10^{17}$ & 4.083636 & 15.706239\\
$8.1\times10^{17}$ & 3.858084 & 17.844395\\\bottomrule
\end{tabular}
\end{table}

For the fixed 41.0M model, more RNA training reduces in-domain loss from 4.0836 to 3.8581 while increasing joint loss from 15.7062 to 17.8444 (Table~\ref{tab:pub-rna-example}). Both are measured on fixed test sets. 
\FloatBarrier
\section{Downstream Adaptation and Evaluation}
\label{app:downstream}
\label{app:downstream_evaluation}

Downstream experiments initialize from the 0.55B and 1.44B multidomain pretrained models and fine-tune by task, retaining the common graph representation and tokenizer.

\subsection{Tasks and datasets}

Table~\ref{tab:pub-tasks} summarizes task inputs and outputs. MolToken always generates discrete graph tokens. Three-dimensional computations, such as structure prediction, are post-generation evaluation tools rather than model inputs or outputs.

\begin{table}[!htbp]\centering\small
\caption{Downstream conditions and generation targets.}\label{tab:pub-tasks}
\begin{tabularx}{\linewidth}{lYY}\toprule
Dataset/evaluation & Condition & Target\\\midrule
MOSES & None & Small molecule\\
GuacaMol & None & Small molecule\\
RAbD & Antibody sequence flanking CDR-H3; target length & CDR-H3 sequence\\
TCR External-13/Top-20 & pMHC & CDR3$\beta$ sequence\\
Rfam-17 & RNA family & RNA sequence\\
DPLM protein evaluation & Target residue count & Protein sequence\\
DNA-Diffusion & Cell type & 200-bp DNA\\
PepBench-Gen & Target residue count & 5--80-aa peptide\\\bottomrule
\end{tabularx}
\end{table}

Validation splits are drawn from each task's training source for early stopping and model selection. Table~\ref{tab:pub-sft-splits} reports fine-tuning sizes.

\begin{table}[!htbp]\centering\small
\caption{Fine-tuning data sizes. Validation is used for model selection only.}\label{tab:pub-sft-splits}
\begin{tabular}{lrr}\toprule
Task & Training records & Validation records\\\midrule
MOSES & 1,568,791 & 15,872\\
GuacaMol & 1,260,235 & 12,856\\
RAbD & 8,150 & 496\\
TCR & 308,251 & 16,184\\
Rfam-17 & 298,364 & 63,938\\
Protein generation & 459,233 & 24,089\\
DNA generation & 37,292 & \hphantom{0.0000}\\
PepBench-Gen & 49,077 & 10,520\\\bottomrule
\end{tabular}
\end{table}

MOSES uses all 1,584,663 official training molecules. Of 1,273,104 GuacaMol training records; the remainder are split for training and validation. Protein generation selects UniRef50 sequences of exactly 100, 200, 300, or 400 residues. Representation and context screening retain 508,738 records, including an additional held-out set of 25,416. Another 858 sequences exceed the full 512-token context and two exceed ring-marker capacity; these are excluded from training.

The length-screened Rfam-17 collection has 529,585 records, of which 426,248 are accepted by the fixed representation. Beyond the training and validation sets in the table, 63,946 records are held out. Two RF01960 training targets are shortened from 1,808 to 1,801 nt to reduce their contexts from 514 to 512 tokens; evaluation references retain their original lengths. Released DNA-Diffusion assets contain 11,968 sequences of length 200 bp for each of four cell categories, with chr1/chr2 held out in the released split. 

Pretraining and some downstream datasets share source databases. Novelty is measured against the reference collection specified for each metric. PepBench-Gen evaluates distribution modeling under exposure to the source collection.

\subsection{Conditioning interface and fine-tuning}

\paragraph{Input representation.}
Molecular conditions use the same FDDFS/BPE encoding and directly enter the model's token embeddings; multiple molecules are joined with component delimiters. A frozen MPNet encoder maps text conditions to 768-dimensional token-level states. Two linear layers with GELU project these states into the model embedding space, with a learned scale for embedding-norm matching. The projected sequence is a continuous prefix, not a single pooled vector.

Five fixed domain-type embeddings identify the target domain; no task-specific vocabulary expansion is used. Added embeddings are initialized from the mean of the original embedding distribution, and input/output weights remain tied. The target sequence is
\[
[\mathrm{TYPE}_k,\mathrm{BOS},t_1,\ldots,t_m,\mathrm{EOS}].
\]
Conditions, type markers, BOS, and PAD are excluded from supervision; only target content and EOS contribute to loss. The combined condition and target context is at most 512 tokens.

\paragraph{Two-stage training.}
Alignment freezes the pretrained Transformer and optimizes conditioning projections and domain-type embeddings. Full fine-tuning starts from the matching Alignment checkpoint with the best validation loss and unfreezes the Transformer and projections, while keeping the text encoder frozen. Each stage runs for at most 100 epochs, with early stopping after five consecutive epochs without an improvement of at least 0.001 in validation loss. Final evaluation uses the best Full checkpoint, not the stopping-epoch checkpoint or a test-selected model.

Learning rates are $10^{-4}$ for Alignment and $5\times10^{-5}$ for Full, with weight decay 0.1, 3\% linear warmup followed by cosine decay to 10\% of peak, and gradient-norm clipping at 1.0. Each epoch retains its final short batch. 

\paragraph{Reporting.}
We distinguish published results, new samples from released models, and rescoring of released predictions. Unless stated otherwise, MolToken uses the predetermined sampling seed 42. Variation over sampling runs is not variation over independently trained models. The two capacities share task definitions and selection rules.

\subsection{Small-molecule distribution learning}

\paragraph{Generation and molecular decoding.}
BPE expansion and FDDFS decoding reconstruct attributed graphs, which are converted to RDKit molecules and canonical SMILES under fixed valence and hydrogen-assignment rules. Conversion preserves generated heavy atoms and connectivity. Invalid outputs remain in the request denominator. 

\subsubsection{MOSES}
We use the official MOSES procedure \citep{polykovskiy2020molecular}, generating 30,000 raw samples per model and evaluating against Test and the scaffold-separated TestSF. Validity is the fraction of all requests that yield valid molecules. Unique@$K$ measures canonical uniqueness among the first $K$ valid outputs. Novelty compares unique valid generated molecules with the training reference. Filters is the fraction of valid molecules passing the official chemical filters.

FCD is the Fr\'echet distance between ChemNet feature distributions:
\begin{equation}
\operatorname{FD}(A,B)=\|\mu_A-\mu_B\|_2^2+
\operatorname{tr}\!\left[\Sigma_A+\Sigma_B-
2(\Sigma_A^{1/2}\Sigma_B\Sigma_A^{1/2})^{1/2}\right].
\label{eq:pub-frechet}
\end{equation}
SNN averages each generated molecule's maximum fingerprint Tanimoto similarity to the reference set. Frag and Scaf are cosine similarities between BRICS-fragment and Bemis--Murcko-scaffold count distributions, respectively. Internal diversity is
\begin{equation}
\operatorname{IntDiv}_p(G)=1-\left[\frac{1}{|G|^2}
\sum_{g,g'\in G}\operatorname{Tan}(g,g')^p\right]^{1/p},\qquad p\in\{1,2\},
\end{equation}
where $G$ contains valid outputs. Differences in logP, SA, QED, and MW distributions use one-dimensional Wasserstein distance. Except for validity, metrics follow the official valid-sample handling rules.
\begin{table}[!htbp]\centering\footnotesize
\setlength{\tabcolsep}{4pt}
\caption{MOSES validity, uniqueness, novelty, and internal diversity. $\dagger$ denotes published means.}\label{tab:pub-moses-validity}
\begin{tabular}{lrrrrrrr}\toprule
Model & Valid. & Uniq.@1k & Uniq.@10k & Filters & Novelty & IntDiv$_1$ & IntDiv$_2$\\\midrule
CharRNN$^\dagger$ & 0.9748 & 1.0000 & 0.9994 & 0.9943 & 0.8419 & 0.8562 & 0.8503\\
VAE$^\dagger$ & 0.9767 & 1.0000 & 0.9984 & 0.9970 & 0.6949 & 0.8558 & 0.8498\\
JTN-VAE$^\dagger$ & 1.0000 & 1.0000 & 0.9996 & 0.9760 & 0.9143 & 0.8551 & 0.8493\\
BioMatrix-1.7B-SFT & 0.9980 & 1.0000 & 0.9990 & 0.9120 & 0.8377 & 0.8667 & 0.8608\\
BioMatrix-4B-SFT   & 0.9994 & 1.0000 & 0.9988 & 0.9112 & 0.7949 & 0.8660 & 0.8602\\
MolToken-0.55B & 0.9766 & 1.0000 & 0.9992 & 0.9792 & 0.8402 & 0.8576 & 0.8515\\
MolToken-1.44B & 0.9855 & 0.9997 & 0.9992 & 0.9808 & 0.8206 & 0.8576 & 0.8516\\
\bottomrule\end{tabular}\end{table}
\begin{table}[!htbp]\centering\small
\setlength{\tabcolsep}{4pt}
\caption{MOSES distribution similarity. Lower FCD and higher SNN, Frag, and Scaf are better. $\dagger$ denotes published results.}\label{tab:pub-moses-similarity}
\begin{tabular}{llrrrr}\toprule
Model & Reference & FCD & SNN & Frag & Scaf\\\midrule
CharRNN$^\dagger$ & Test & 0.0732 & 0.6015 & 0.9998 & 0.9242\\
CharRNN$^\dagger$ & TestSF & 0.5204 & 0.5649 & 0.9983 & 0.1101\\
VAE$^\dagger$ & Test & 0.0990 & 0.6257 & 0.9994 & 0.9386\\
VAE$^\dagger$ & TestSF & 0.5670 & 0.5783 & 0.9984 & 0.0588\\
JTN-VAE$^\dagger$ & Test & 0.3954 & 0.5477 & 0.9965 & 0.8964\\
JTN-VAE$^\dagger$ & TestSF & 0.9382 & 0.5194 & 0.9947 & 0.1009\\
BioMatrix-1.7B-SFT & Test   & 1.5591 & 0.5583 & 0.9918 & 0.8542\\
BioMatrix-1.7B-SFT & TestSF & 1.9500 & 0.5306 & 0.9906 & 0.2134\\
BioMatrix-4B-SFT   & Test   & 1.5424 & 0.5675 & 0.9934 & 0.8490\\
BioMatrix-4B-SFT   & TestSF & 1.9501 & 0.5369 & 0.9925 & 0.2021\\
MolToken-0.55B & Test   & 0.1117 & 0.5997 & 1.0000 & 0.9216\\
MolToken-0.55B & TestSF & 0.5963 & 0.5645 & 1.0000 & 0.1353\\
MolToken-1.44B & Test   & 0.1009 & 0.6048 & 1.0000 & 0.9251\\
MolToken-1.44B & TestSF & 0.5850 & 0.5669 & 1.0000 & 0.1190\\
\bottomrule\end{tabular}\end{table}
\begin{table}[!htbp]\centering\small
\setlength{\tabcolsep}{4pt}
\caption{MOSES property-distribution Wasserstein distances; lower is better.}\label{tab:pub-moses-properties}
\begin{tabular}{lrrrr}\toprule
Model & logP & SA & QED & MW\\\midrule
BioMatrix-1.7B-SFT & 0.4519 & 0.1687 & 0.0956 & 35.5553\\
BioMatrix-4B-SFT   & 0.4291 & 0.1583 & 0.0948 & 35.9346\\
MolToken-0.55B & 0.1146 & 0.0175 & 0.0145 & 9.3647\\
MolToken-1.44B & 0.0999 & 0.0176 & 0.0137 & 8.5464\\
\bottomrule\end{tabular}\end{table}

MolToken-0.55B and MolToken-1.44B achieve mean Test FCDs of 0.1117 and 0.1009, and mean TestSF FCDs of 0.5963 and 0.5850, respectively. Internal diversity is close to published baselines, whereas novelty is lower than CharRNN and JTN-VAE.

\subsubsection{GuacaMol}
Distribution learning uses GuacaMol 0.5.5 \citep{brown2019guacamol}. Each metric requests 10,000 samples and retains the official retries for obtaining valid or unique sets. The full five-metric evaluation can therefore require more than 10,000 raw draws.

The FCD score is $\exp(-0.2\,\mathrm{FCD})$, with larger values better. The KL score averages $\exp(-\mathrm{KL})$ across the official descriptor comparisons, using their prescribed continuous and discrete estimators. Validity, uniqueness, and novelty follow their respective native sampling procedures.
\begin{table}[!htbp]\centering\small
\setlength{\tabcolsep}{4pt}
\caption{GuacaMol distribution learning; higher is better. $\dagger$ denotes published results. The random sampler is a training-distribution reference.}\label{tab:pub-guacamol}
\begin{tabular}{lrrrrr}\toprule
Model & Validity & Uniqueness & Novelty & KL score & FCD score\\\midrule
Random sampler$^\dagger$ & 1.0000 & 0.9970 & 0.0000 & 0.9980 & 0.9290\\
SMILES LSTM$^\dagger$ & 0.9590 & 1.0000 & 0.9120 & 0.9910 & 0.9130\\
Graph MCTS$^\dagger$ & 1.0000 & 1.0000 & 0.9940 & 0.5220 & 0.0150\\
AAE$^\dagger$ & 0.8220 & 1.0000 & 0.9980 & 0.8860 & 0.5290\\
ORGAN$^\dagger$ & 0.3790 & 0.8410 & 0.6870 & 0.2670 & ---\\
VAE$^\dagger$ & 0.8700 & 0.9990 & 0.9740 & 0.9820 & 0.8630\\
BioMatrix-1.7B-SFT & 0.9986 & 0.9998 & 0.9350 & 0.8979 & 0.6159\\
BioMatrix-4B-SFT   & 0.9993 & 0.9996 & 0.8855 & 0.8886 & 0.5922\\
MolToken-0.55B & 0.9381 & 0.9996 & 0.9612 & 0.9786 & 0.8951\\
MolToken-1.44B & 0.9513 & 0.9999 & 0.9485 & 0.9812 & 0.8992\\
\bottomrule\end{tabular}\end{table}
MolToken-0.55B and MolToken-1.44B obtain FCD scores of 0.8951 and 0.8992, with KL scores of 0.9786 and 0.9812. Their novelty remains below several published baselines. The training-set random sampler is a distributional reference, not a model capable of novel generation.

\subsection{Antibody CDR-H3 completion}
\label{app:rabd}

\paragraph{Data and task.}
We use all 58 RAbD test cases released in the RefineGNN repository \citep{jin2022iterative}. The paper describes a 60-case collection, so we rerun RefineGNN using the authors' released weights and native sampling procedure on the same 58 cases. Table~\ref{tab:pub-rabd} reports this rerun alongside MolToken.

MolToken is conditioned on cropped antibody sequences flanking CDR-H3 and the requested residue count, and generates the entire CDR-H3 without structural coordinates. The 8,646 official training-source records are grouped by exact cropped sequence and split with seed 42 into 8,150 training and 496 internal validation records. The longest complete encoded context is 102 tokens. We retain the released split.

\paragraph{Sampling and ranking.}
MolToken generates 10,000 raw candidates per case at temperature 1 and top-$p=1$, without top-$k$ truncation, using free EOS generation and sampling seed 7. Candidates are ranked by the complete BPE-path negative log probability, including EOS, divided by the requested residue count. The top 100 per case yield 5,800 selected candidates. Duplicates and invalid outputs remain, and ranking uses only model probabilities. RefineGNN retains its structurally supervised, fixed-length amino-acid generation model and native probability ranking.

\paragraph{Amino-acid recovery.}
We apply the revised prefix-$L$ AAR uniformly to the fixed candidate sets. For reference length $L_j$, only the first $L_j$ original positions of a valid output are compared; missing positions and invalid outputs contribute zero, and overlong tails are ignored. If $I(x)$ indicates complete decoding to a valid amino-acid sequence,
\begin{equation}
\operatorname{AAR}_{\mathrm{prefix}}=
\frac{\displaystyle\sum_{j=1}^{58}\sum_{m=1}^{100}
 I(x_{jm})\sum_{i=1}^{\min(|x_{jm}|,L_j)}\mathbf{1}\{x_{jm,i}=y_{j,i}\}}
{\displaystyle\sum_{j=1}^{58}100L_j}.
\end{equation}
The denominator is fixed at 75,400 and matches are counted at their original positions. All evaluated models use the same scoring function, with candidates ranked before scoring. For RefineGNN's valid, prescribed-length outputs, this definition equals its native AAR. Table~\ref{tab:pub-rabd} also reports validity and exact-length rates.
\begin{table}[!htbp]\centering\small
\setlength{\tabcolsep}{4pt}
\caption{Results on the 58 released RAbD cases (\%). AAR uses the prefix-$L$ adaptation. Raw validity divides by 580,000 requests; selected validity and exact-length rates divide by 5,800 slots. RefineGNN is rerun on the same collection with released weights; its raw validity was not retained and is left blank.}\label{tab:pub-rabd}
\begin{tabular}{lrrrr}\toprule
Model & Adapted AAR & Raw valid. & Selected valid. & Selected exact length\\\midrule
RefineGNN & 34.8064 & --- & 100.0000 & 100.0000\\
BioMatrix-1.7B-SFT & 23.7082 & 87.6666 & 83.7414 & 3.5690\\
BioMatrix-4B-SFT   & 21.2188 & 25.0002 & 37.9310 & 1.7241\\
MolToken-0.55B & 38.2772 & 64.6903 & 96.2069 & 47.8793\\
MolToken-1.44B & 37.6923 & 67.2264 & 98.0517 & 46.3448\\\bottomrule
\end{tabular}
\end{table}

\paragraph{Results.}
MolToken-0.55B and MolToken-1.44B recover 28,861 and 28,420 positions, yielding prefix-$L$ AARs of 38.2772\% and 37.6923\%, respectively. RefineGNN recovers 26,244 positions on the same collection, with an AAR of 34.8064\%.

\subsection{pMHC-conditioned TCR generation}

The condition is pMHC and the target is a CDR3$\beta$ sequence, without structural coordinates. We use the data and scoring methods released with TCRT5 \citep{karthikeyan2025conditional}, reporting External-13 and auxiliary Top-20 evaluations.

\paragraph{External-13.}
We generate 1,000 ordered outputs for each of 13 pMHC groups. MolToken uses 1,000-beam decoding with at most 25 BPE tokens and a no-repeat 5-gram constraint. The constraint applies to BPE tokens and is not identical to an amino-acid-token constraint.

Exact match counts outputs identical to any reference in the group, including repeated hits as separate slots. Recovery selects a nearest same-length reference when available and computes positional recovery; otherwise, the released implementation uses $1-d_{\rm edit}/|r|$. We count outputs with recovery at least 90\%. GIANA 4.1 jointly clusters generated and reference sequences in CDR3-only mode and counts generated outputs assigned to clusters containing a reference.
\begin{table}[!htbp]\centering\footnotesize
\setlength{\tabcolsep}{3pt}
\caption{TCR External-13 hit counts: mean $\pm$ sample standard deviation across groups (total hits). Higher is better. Released denotes rescored released predictions; resampled denotes new outputs from the released model.}\label{tab:pub-tcr-external}
\begin{tabular}{llrrr}\toprule
Model & Source & Exact & Recovery $\ge90\%$ & GIANA\\\midrule
TCRT5 FT & Resampled & 0.231 \(\pm\) 0.599 (3) & 3.077 \(\pm\) 4.769 (40) & 6.462 \(\pm\) 14.104 (84)\\
TCRT5 & Released & 0.154 \(\pm\) 0.376 (2) & 3.462 \(\pm\) 5.577 (45) & 8.000 \(\pm\) 14.306 (104)\\
GRATCR & Released & 0.000 \(\pm\) 0.000 (0) & 0.538 \(\pm\) 1.941 (7) & 0.000 \(\pm\) 0.000 (0)\\
ER-TRANSFORMER & Released & 0.000 \(\pm\) 0.000 (0) & 0.077 \(\pm\) 0.277 (1) & 0.077 \(\pm\) 0.277 (1)\\
ER-TRANSFORMER+ & Released & 0.077 \(\pm\) 0.277 (1) & 1.923 \(\pm\) 2.100 (25) & 2.154 \(\pm\) 4.200 (28)\\
MolToken-0.55B & This work & 0.231 \(\pm\) 0.599 (3) & 2.692 \(\pm\) 3.860 (35) & 2.231 \(\pm\) 4.952 (29)\\
MolToken-1.44B & This work & 0.154 \(\pm\) 0.376 (2) & 3.154 \(\pm\) 3.648 (41) & 3.077 \(\pm\) 3.639 (40)\\
\bottomrule\end{tabular}\end{table}

Means and sample standard deviations are computed over hit counts in the 13 groups, not percentages. Each ER baseline has 12,956 released outputs; the other methods have 13,000. Missing outputs are not replenished. The two MolToken models decode 12,958 and 12,985 valid sequences; failures remain non-hits. GIANA proximity does not establish experimentally verified binding.

\paragraph{Top-20.}
Each group uses 300 beams to retain 100 outputs, giving 2,000 outputs in total, plus one greedy output per group. All methods use the same ordered collection of 68,416 references. Char-BLEU is character-level corpus BLEU for the greedy outputs. Precision@100, Recall@100, and F1@100 are computed within groups and averaged; recall divides by the smaller of the group reference count and 100. Diversity is the fraction of distinct sequences among all 2,000 slots. Perplexities under different tokenization units are not compared across models.
\begin{table}[!htbp]\centering\footnotesize
\setlength{\tabcolsep}{4pt}
\caption{Auxiliary TCR Top-20 evaluation. P, R, and F1 denote Precision@100, Recall@100, and F1@100. Lower edit distance is better. $\dagger$ denotes author-reported results.}\label{tab:pub-tcr-top20}
\begin{tabular}{lrrrrrrr}\toprule
Model & Char-BLEU & P & R & F1 & Edit dist. & Recovery & Diversity\\\midrule
TCRT5 FT (50k) & 0.9479 & 0.0905 & 0.0905 & 0.0905 & 1.7140 & 0.8492 & 0.6530\\
TCRT5 FT (48k)$^\dagger$ & 0.9643 & 0.0905 & 0.0905 & 0.0905 & 1.7070 & 0.8502 & 0.6500\\
MolToken-0.55B & 0.8483 & 0.0445 & 0.0445 & 0.0445 & 2.2945 & 0.8008 & 0.8750\\
MolToken-1.44B & 0.8810 & 0.0560 & 0.0560 & 0.0560 & 2.1930 & 0.8119 & 0.8045\\
\bottomrule\end{tabular}\end{table}
The 1.44B model improves BLEU, F1, and recovery over 0.55B but remains below TCRT5. Sequence diversity decreases from 0.8750 to 0.8045.

\subsection{RNA-family-conditioned generation}

Rfam-17 follows the 17-family evaluation scope and released covariance models of RfamGen \citep{sumi2024deep}. We request 1,000 sequences per family, conditioned on family ID. Infernal 1.1.3 computes bit scores against the corresponding model with \texttt{cmalign --notrunc --sfile}. Scores are normalized by the family gathering threshold (GA) from Rfam 14.7:
\begin{equation}
S_{\rm rel}(x,k)=\frac{\operatorname{bit}(x,\operatorname{CM}_k)}{\operatorname{GA}_k}.
\end{equation}
For each family, we compute the mean, median, and fraction with $S_{\rm rel}>1$, then average over the 17 families equally. Passing rates use both scored-output and all-request denominators; coverage is the scored fraction of requests.
\begin{table}[!htbp]\centering\footnotesize
\setlength{\tabcolsep}{4pt}
\caption{Equal-family averages on Rfam-17. $\dagger$ denotes aggregates of released scores. GA/scored uses the indicated denominators. Blanks denote unavailable results.}\label{tab:pub-rfam}
\begin{tabular}{lrrrrr}\toprule
Model & Rel. mean & Rel. median & GA/scored \\\midrule
RfamGen$^\dagger$ & 6.7585 & 6.7678 & 99.0392\% \\
GCVAE$^\dagger$ & 5.9575 & 5.9871 & 99.2011\% \\
GVAE$^\dagger$ & 0.2731 & 0.2306 & 14.9934\% \\
CVAE$^\dagger$ & 0.0848 & 0.0042 & 10.1108\% \\
MolToken-0.55B & 5.0443 & 5.3020 & 74.7561\% \\
MolToken-1.44B & 5.1659 & 5.2994 & 74.2669\% \\
\bottomrule\end{tabular}\end{table}
\begin{table}[!htbp]\centering\footnotesize
\caption{MolToken-0.55B by RNA family, with 1,000 requests per family. }\label{tab:rfam-families}
\begin{tabular}{lrrrrr}\toprule
Family & Scored/request & Rel. mean & Rel. median & GA/request & GA/scored\\\midrule
RF00001 & 955/1000 & 1.7555 & 1.7661 & 805/1000 (80.50\%) & 84.29\%\\
RF00003 & 916/1000 & 1.4603 & 1.6771 & 715/1000 (71.50\%) & 78.06\%\\
RF00004 & 854/1000 & 2.1656 & 2.4598 & 669/1000 (66.90\%) & 78.34\%\\
RF00017 & 819/1000 & 1.0404 & 1.0209 & 489/1000 (48.90\%) & 59.71\%\\
RF00029 & 905/1000 & 0.8757 & 1.0470 & 497/1000 (49.70\%) & 54.92\%\\
RF00059 & 940/1000 & 0.9905 & 1.1362 & 608/1000 (60.80\%) & 64.68\%\\
RF00100 & 409/1000 & 3.2551 & 3.6171 & 305/1000 (30.50\%) & 74.57\%\\
RF00163 & 983/1000 & 1.1912 & 1.2276 & 815/1000 (81.50\%) & 82.91\%\\
RF00174 & 778/1000 & 1.7194 & 2.2250 & 536/1000 (53.60\%) & 68.89\%\\
RF00177 & 34/1000 & 30.4673 & 31.4598 & 33/1000 (3.30\%) & 97.06\%\\
RF00230 & 821/1000 & 0.6222 & 0.6300 & 54/1000 (5.40\%) & 6.58\%\\
RF00906 & 975/1000 & 1.3087 & 1.3274 & 862/1000 (86.20\%) & 88.41\%\\
RF00994 & 938/1000 & 1.0533 & 1.1003 & 695/1000 (69.50\%) & 74.09\%\\
RF01960 & 49/1000 & 33.7396 & 35.2640 & 47/1000 (4.70\%) & 95.92\%\\
RF02271 & 974/1000 & 1.1698 & 1.1774 & 846/1000 (84.60\%) & 86.86\%\\
RF04021 & 977/1000 & 1.3181 & 1.3368 & 819/1000 (81.90\%) & 83.83\%\\
RF04088 & 896/1000 & 1.6196 & 1.6620 & 822/1000 (82.20\%) & 91.74\%\\
\bottomrule\end{tabular}\end{table}

Baselines use released family scores. 

\subsection{Length-conditioned protein generation}

Following the DPLM evaluation design \citep{wang2024diffusion}, we request 40 sequences at each length of 100, 200, 300, and 400 residues. MolToken uses a textual length condition and free EOS, whereas DPLM fixes length through the number of masked positions. We report exact-length rate, successful-folding coverage, and structure quality separately.

ESMFold predicts structures. pLDDT is first averaged over each sequence's residues, then within each length group, then equally over the four groups. Inner-TM uses fast TM-align, normalized by the first chain's length, and averages ordered pairs either including or excluding self-pairs. Lower inner-TM indicates greater diversity among predicted structures, not higher quality of each structure.
\begin{table}[!htbp]\centering\footnotesize
\setlength{\tabcolsep}{4pt}
\caption{Protein generation with 40 requests at each of four lengths. Inner-TM is shown with and without self-pairs. }\label{tab:pub-protein-local}
\begin{tabular}{lrrrrrr}\toprule
Model/reference & Fold coverage & Exact length & pLDDT & TM$_{\rm self}$ & TM$_{\rm no\ self}$ \\\midrule
DPLM150M & 100.000\% & 100.00\% & 81.8768 & 0.2929 & 0.2748 \\
MolToken-0.55B & 66.250\% & 18.75\% & 35.1518 & 0.2942 & 0.2655 \\
MolToken-1.44B & 76.875\% & 27.50\% & 34.3455 & 0.2937 & 0.2694 \\
Natural UniRef50 & 100.000\% & 100.00\% & 63.7940 & 0.2556 & 0.2365 \\
\bottomrule\end{tabular}\end{table}
\begin{table}[!htbp]\centering\small
\setlength{\tabcolsep}{4pt}
\caption{pLDDT reported in the DPLM paper. The last column is the equal-length-group mean.}\label{tab:pub-protein-published}
\begin{tabular}{lrrrrr}\toprule
Model & 100 aa & 200 aa & 300 aa & 400 aa & Mean\\\midrule
DPLM150M & 73.31 & 84.30 & 84.82 & 86.90 & 82.3325\\
DPLM650M & 74.00 & 85.61 & 85.91 & 88.16 & 83.4200\\
DPLM3B & 77.78 & 86.16 & 87.39 & 90.06 & 85.3475\\
\bottomrule\end{tabular}\end{table}

MolToken pLDDT is measured only on successfully folded outputs and is lower than DPLM's. Coverage and exact-length rates are shown separately. Natural UniRef50 sequences serve as a data reference. Published values and newly generated results appear in separate tables.

\subsection{Cell-type-conditioned DNA generation}

DNA-Diffusion designs 200-bp regulatory sequences conditioned on cell type \citep{dasilva2026designing}. MolToken requests 1,000 outputs each for GM12878, K562, and HepG2 at temperature 1 and top-$p=1$, without top-$k$ restriction, with at most 128 BPE tokens and sampling seed 20260902. Strict validity requires successful decoding, an ACGT-only alphabet, and exactly 200 bp.
\begin{table}[!htbp]\centering\small
\setlength{\tabcolsep}{4pt}
\caption{DNA sequence validity over all requests, and uniqueness within valid outputs.}\label{tab:pub-dna-validity}
\begin{tabular}{lrr}\toprule
Model & Strict 200-bp validity & Uniqueness\\\midrule
MolToken-0.55B & 39.0\% & 100.0\%\\
MolToken-1.44B & 37.9\% & 100.0\%\\
\bottomrule\end{tabular}\end{table}

Table~\ref{tab:pub-dna-validity} reports sequence validity. Table~\ref{tab:pub-dna-official} lists cell-specific motif-distribution results, with uncompleted entries left blank.
\begin{table}[!htbp]\centering\small
\setlength{\tabcolsep}{4pt}
\caption{Motif-distribution comparison under the DNA-Diffusion protocol ($1-\mathrm{Gini}$). $\dagger$ denotes released results from Figure 7c of the original paper.}\label{tab:pub-dna-official}
\begin{tabular}{lrrr}\toprule
Model/reference & GM12878 & K562 & HepG2\\\midrule
DNA-Diffusion$^\dagger$ & 0.5283 & 0.5465 & 0.5204\\
Training reference$^\dagger$ & 0.5896 & 0.5688 & 0.5960\\
MolToken-0.55B & \hphantom{0.0000} & \hphantom{0.0000} & \hphantom{0.0000}\\
MolToken-1.44B & \hphantom{0.0000} & \hphantom{0.0000} & \hphantom{0.0000}\\
\bottomrule\end{tabular}\end{table}

\subsection{Length-conditioned peptide generation}

PepBench-Gen is constructed from PepBenchmark sources to evaluate distribution modeling of 5--80-aa peptides; it is not the dataset's official generation leaderboard. Target lengths are sampled once from the training distribution. Each MolToken model and an amino-acid-frequency baseline generate 10,000 sequences for each seed in $\{42,43,44\}$. The baseline samples residues independently at the requested length; MolToken uses a length prompt and free EOS.

Validity requires graph decoding, normal EOS termination, the standard 20-amino-acid alphabet, and the specified length range. Uniqueness and novelty use valid outputs, with novelty measured against both the fine-tuning training set and the full amino-acid source collection of 109,513,498 sequences. Nearest-reference distance is
\begin{equation}
d_{\rm near}(g,\mathcal R)=\min_{r\in\mathcal R}
\frac{d_{\rm Lev}(g,r)}{\max(|g|,|r|)}.
\end{equation}
Internal diversity is the mean pairwise normalized edit distance over at most 2,000 outputs sampled without replacement.

Feature-distribution metrics use ESM2-t6-8M layer-6 representations averaged over actual residues, excluding special symbols, yielding 320 features per sequence. ESM-FBD uses ~\eqref{eq:pub-frechet}. Precision and recall measure feature coverage with $k=3$ nearest-neighbor balls. Pseudo-perplexity masks residues individually:
\begin{equation}
\operatorname{pPPL}(x)=\exp\left[-\frac{1}{|x|}\sum_i\log p(x_i\mid x_{\setminus i})\right],
\end{equation}
then averages over valid outputs. Amino-acid composition and length distributions use base-2 Jensen--Shannon divergence, without the square root.
\begin{table}[!htbp]\centering\footnotesize
\setlength{\tabcolsep}{4pt}
\caption{PepBench-Gen means and sample standard deviations over three sampling runs. All ESM metrics use valid outputs. Distances, diversity, and novelty do not establish biological activity.}\label{tab:pub-peptide}
\begin{tabular}{lrrr}\toprule
Metric & \shortstack{AA-frequency\\baseline} & MolToken-0.55B & MolToken-1.44B\\\midrule
Validity  & 1.0000 \(\pm\) 0.0000 & 0.7926 \(\pm\) 0.0014 & 0.8073 \(\pm\) 0.0041\\
Uniqueness  & 1.0000 \(\pm\) 0.0001 & 0.9969 \(\pm\) 0.0009 & 0.9959 \(\pm\) 0.0006\\
Novelty / SFT train  & 1.0000 \(\pm\) 0.0001 & 0.9730 \(\pm\) 0.0005 & 0.9634 \(\pm\) 0.0010\\
Nearest distance / SFT train  & 0.5576 \(\pm\) 0.0015 & 0.4800 \(\pm\) 0.0007 & 0.4722 \(\pm\) 0.0024\\
Novelty / AA source  & 1.0000 \(\pm\) 0.0001 & 0.9688 \(\pm\) 0.0009 & 0.9591 \(\pm\) 0.0012\\
Nearest distance / AA source  & 0.5025 \(\pm\) 0.0015 & 0.4361 \(\pm\) 0.0008 & 0.4294 \(\pm\) 0.0025\\
Diversity  & 0.8599 \(\pm\) 0.0005 & 0.8737 \(\pm\) 0.0010 & 0.8732 \(\pm\) 0.0009\\
ESM-FBD  & 2.5033 \(\pm\) 0.0177 & 0.2378 \(\pm\) 0.0022 & 0.2252 \(\pm\) 0.0052\\
ESM-pPPL  & 21.3898 \(\pm\) 0.0393 & 18.0448 \(\pm\) 0.0168 & 18.0181 \(\pm\) 0.0618\\
Precision  & 0.8646 \(\pm\) 0.0065 & 0.7839 \(\pm\) 0.0051 & 0.7924 \(\pm\) 0.0034\\
Recall  & 0.5022 \(\pm\) 0.0179 & 0.8689 \(\pm\) 0.0036 & 0.8656 \(\pm\) 0.0030\\
AA JSD  & 0.000039 \(\pm\) 0.000014 & 0.001527 \(\pm\) 0.000114 & 0.001307 \(\pm\) 0.000099\\
Length JSD  & 0.001491 \(\pm\) 0.000173 & 0.009015 \(\pm\) 0.000098 & 0.009589 \(\pm\) 0.000657\\
Exact-length rate & 1.0000 $\pm$ 0.0000 & 0.5607 $\pm$ 0.0040 & 0.5548 $\pm$ 0.0074\\
\bottomrule\end{tabular}\end{table}

Reported means and sample standard deviations summarize three sampling runs from fixed models. MolToken has lower feature-distribution distances than the frequency baseline but lower validity. The 1.44B model does not improve novelty or recall over 0.55B.
\FloatBarrier

\end{document}